\pdfoutput=1
\documentclass{article}
\usepackage{arxiv}
\usepackage[T1]{fontenc}
\usepackage[utf8]{inputenc}

\usepackage{amsmath,amsfonts,bm}

\def\eqref#1{equation~\ref{#1}}

\def\1{\bm{1}}

\DeclareMathAlphabet{\mathsfit}{\encodingdefault}{\sfdefault}{m}{sl}
\SetMathAlphabet{\mathsfit}{bold}{\encodingdefault}{\sfdefault}{bx}{n}

\usepackage{amssymb,graphicx,booktabs,array,tabularx}
\usepackage{microtype}
\newcolumntype{Y}{>{\raggedright\arraybackslash}X}
\usepackage{algorithm,algpseudocode}
\usepackage{natbib}
\setcitestyle{authoryear,round,citesep={;},aysep={,},yysep={;}}
\usepackage{xcolor}
\DeclareRobustCommand{\rev}[1]{#1}
\newenvironment{revisionblock}{}{}
\usepackage[hidelinks]{hyperref}
\usepackage{placeins}
\providecommand{\llbracket}{[\![}
\providecommand{\rrbracket}{]\!]}
\renewcommand{\eqref}[1]{(\ref{#1})}
\newcommand{\method}{\textsc{AudienceDeck}}
\let\origmaketitle\maketitle
\let\origthanks\thanks
\title{Translating Research to Slides:\\
Audience-Grounded Presentation Generation\\
via Verifiable Transduction Graphs}
\author{%
  Runze Li$^{1,2}$,\quad Lingyong Yan$^{1,}$\thanks{Corresponding author.},\quad Yukun Zhao$^{3}$,\quad Jingcheng Shang$^{4}$,\quad Yucheng Shen$^{5}$,\\[3pt]
  \textbf{Kexin Wang$^{6,1}$,\quad Weixian Shi$^{1}$,\quad Shuaiqiang Wang$^{1}$,\quad Jianmin Wu$^{1}$}\\[8pt]
  \normalfont
  $^{1}$Baidu, Inc.\quad
  $^{2}$Harbin University of Science and Technology\quad
  $^{3}$Shandong University\\[2pt]
  \normalfont
  $^{4}$Institute of Computing Technology, Chinese Academy of Sciences\\[2pt]
  \normalfont
  $^{5}$Soochow University\quad
  $^{6}$Tsinghua University
}
\date{}
\renewcommand{\undertitle}{}
\renewcommand{\shorttitle}{AudienceDeck}
\hypersetup{
  pdftitle={Translating Research to Slides: Audience-Grounded Presentation Generation via Verifiable Transduction Graphs},
  pdfauthor={Runze Li, Lingyong Yan, Yukun Zhao, Jingcheng Shang, Yucheng Shen, Kexin Wang, Weixian Shi, Shuaiqiang Wang, Jianmin Wu}
}
\begin{document}
\maketitle
\begin{abstract}
Generating a scientific talk from a paper is a constrained translation problem: one shared deck must serve listeners with different knowledge and goals while preserving evidence, required conditions, and claim scope.
Prior systems address important components of presentation generation---including source-content organization, audience-conditioned planning, and render-grounded refinement---but generally leave implicit how a shared narrative links source meaning to audience purpose, presentation order, and preservation requirements.
We formulate this setting as \emph{joint-audience semantic transduction}: audience needs may change expression and order, but cannot authorize unsupported claims.
\method\ aligns source-anchored semantic units and audience specifications into a frozen contract defining evidence bindings, audience goals, required conditions, and presentation budgets.
Each adaptation becomes an executable transduction graph that records source meaning, transformation operation, story role, and conditions that must remain visible.
Complete candidates are filtered by fidelity, core coverage, structure, slide, and time budgets; claims exposed before their required conditions are rejected before selection.
\rev{A prefix-sensitive selector compares feasible graphs by prefix inference risk and final audience goal attainment, and the selected graph guides traceable slide compilation, rendered-output verification, and bounded repair.}
On Academic50, \method\ ranks first \rev{among the seven primary systems} in macro coverage (0.7811), correctness (0.9744), and correctness-discounted time efficiency (1.9604), while ranking second in uncorrected time efficiency (2.015).
On ArcBench, \rev{\method\ reaches 86.6 on Judge and 83.8 on Quiz, outperforming a joint-audience ArcDeck baseline by 19.0 and 1.6 points.
In a separate 28-paper ablation under terminal selection, replacing a structured outline with the executable transduction graph raises Quiz by 8.29 points and Judge by 1.28 points.}
\end{abstract}

\section{Introduction}
\label{sec:intro}

Turning a research paper into a live presentation changes how scientific
evidence reaches its audience. Readers can revisit definitions, inspect
qualifications, and choose their own path through a paper; listeners encounter
a speaker-guided sequence under limited time and slide budgets~\citep{sun2021d2s,fu2022doc2ppt,ozden2026arcdeck}. \rev{In a conference talk or departmental seminar, one listener may need an unfamiliar metric explained,
another may want technical evidence for a key comparison, and both may ask under what conditions a reported finding
applies~\citep{mondal2024persona,chen2026xslides}. Whereas separate tailored decks suit audiences who receive independent materials, a single shared talk must coordinate what to explain, substantiate, and qualify within one sequence.}

Recent systems address important parts of this problem. Audience-conditioned
planning organizes a talk around its audience and duration~\citep{ozden2026arcdeck}, while render-grounded refinement uses feedback from
realized slides~\citep{tian2026redeck}. A shared narrative also requires each
adaptation to connect a source meaning with its audience purpose, presentation
location, and preservation requirements. An audience brief and a final deck
score alone leave these connections implicit. Representing them during
planning makes both the intended transformation and its constraints available
for verification after rendering.

Unlike ordinary summarization, this setting requires one deck to adapt to different knowledge states
without contradiction, preserve fidelity at each visible prefix, and keep every transformation executable
from source meaning to audience purpose, narrative location, and visible preservation requirements.
These constraints motivate a plan checked before generation and after rendering.

\begin{figure}[t]
  \centering
  \includegraphics[width=\linewidth]{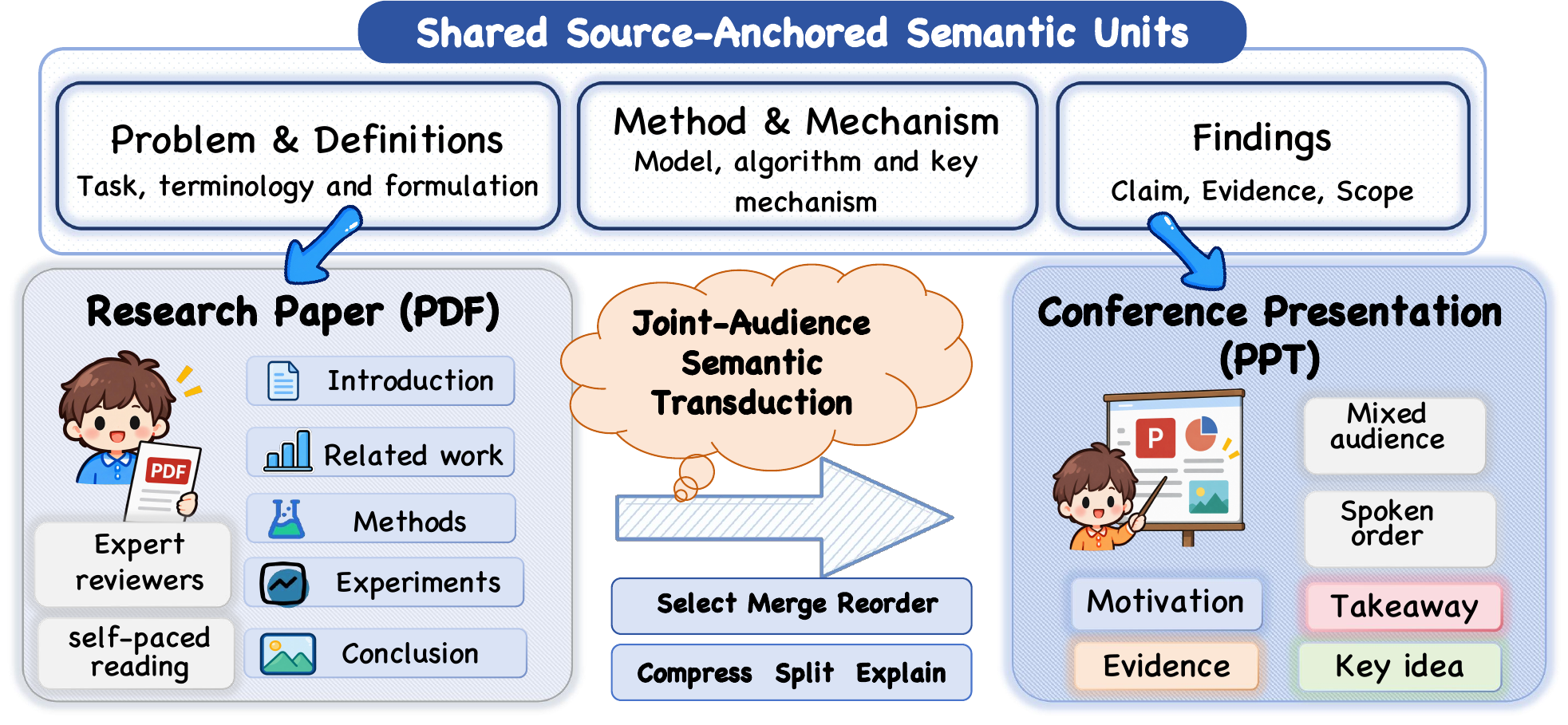}
  \caption{\textbf{Paper-to-slides as semantic transduction.}
  One scientific source supports a paper and a shared talk under different
  communicative constraints. Expression and order may change; retained
  claims remain bound to their evidence and scope. Translation concerns
  communicative form, not language.}
  \label{fig:why_transduction}
\end{figure}

We formulate this requirement as \emph{joint-audience semantic transduction}:
adapting source-supported content into one shared narrative while retaining
its evidence and scope (Figure~\ref{fig:why_transduction}). Fidelity must hold
when a claim becomes public. Presenting a finding before its necessary
condition can imply a broader claim than the source supports; a later caveat
cannot license that earlier statement. Even a properly qualified claim may
invite different inferences across audience views. Accordingly, we first
exclude prefix-level fidelity violations, then compare audience inference risk
over the visible prefix---the slides exposed so far---and goal attainment after
the complete narrative.

\method\ implements this formulation through executable transduction
graphs. It freezes a reviewed source inventory, three task-conditioned
audience views, and a common brief and budget into one contract. Four complete
narrative candidates bind adaptation decisions to source evidence, audience
goals, and story beats. Hard gates exclude violations of fidelity, core
coverage, structure, or budget. Among passing graphs, selection first controls
the worst prefix risk across audience views, then favors terminal goal
attainment within a specified risk tolerance. The selected graph constrains
slide generation and links decisions to visible objects for rendered-output
verification, carrying the same scientific obligations from planning to delivery.

We evaluate \method\ on Academic50, the 50-paper academic subset of
X+Slides, and the 100-paper ArcBench benchmark~\citep{chen2026xslides,ozden2026arcdeck}\rev{, whose narrative, visual, and quiz criteria test generalization beyond the Academic50 protocol. Among the seven primary systems on Academic50, \method\ leads in macro coverage (0.7811), correctness (0.9744), and correctness-discounted time efficiency (1.9604). On ArcBench, it reaches 86.6 on Judge and 83.8 on Quiz; supplying ArcDeck with the same combined Expert/Novice/Adopter prompt yields 67.6 and 82.2, leaving 19.0-point and 1.6-point leads for \method. Controlled studies further isolate key mechanisms: in a separate 28-paper ablation under terminal selection, replacing a structured outline with the transduction graph gains 1.28 Judge and 8.29 Quiz points while prefix-sensitive selection preserves terminal Quiz recovery (92.79 vs.\ 92.75); moreover, blinded evaluation of opening slides across 38 initial--revised pairs (23 papers) shows a 2.18-percentage-point reduction in premature conclusions after gate-guided revision.}

Our contributions are:
\begin{itemize}
  \item We formulate \textbf{joint-audience semantic transduction} for one
  shared, budgeted scientific talk, coupling audience adaptation with source
  fidelity and core-coverage requirements.

  \item We design \textbf{executable transduction graphs} that bind source
  meanings, adaptation decisions, and story beats, carrying preservation
  requirements from planning to traceable realization and visible verification.

  \item We introduce \textbf{prefix-sensitive candidate selection} under a
  common reviewed contract, separating hard feasibility from audience
  inference risk over the narrative and goal attainment at its completion.
\end{itemize}

\section{Related Work}
\label{sec:related}

\begin{figure}[t]
  \centering
  \includegraphics[width=0.88\linewidth]{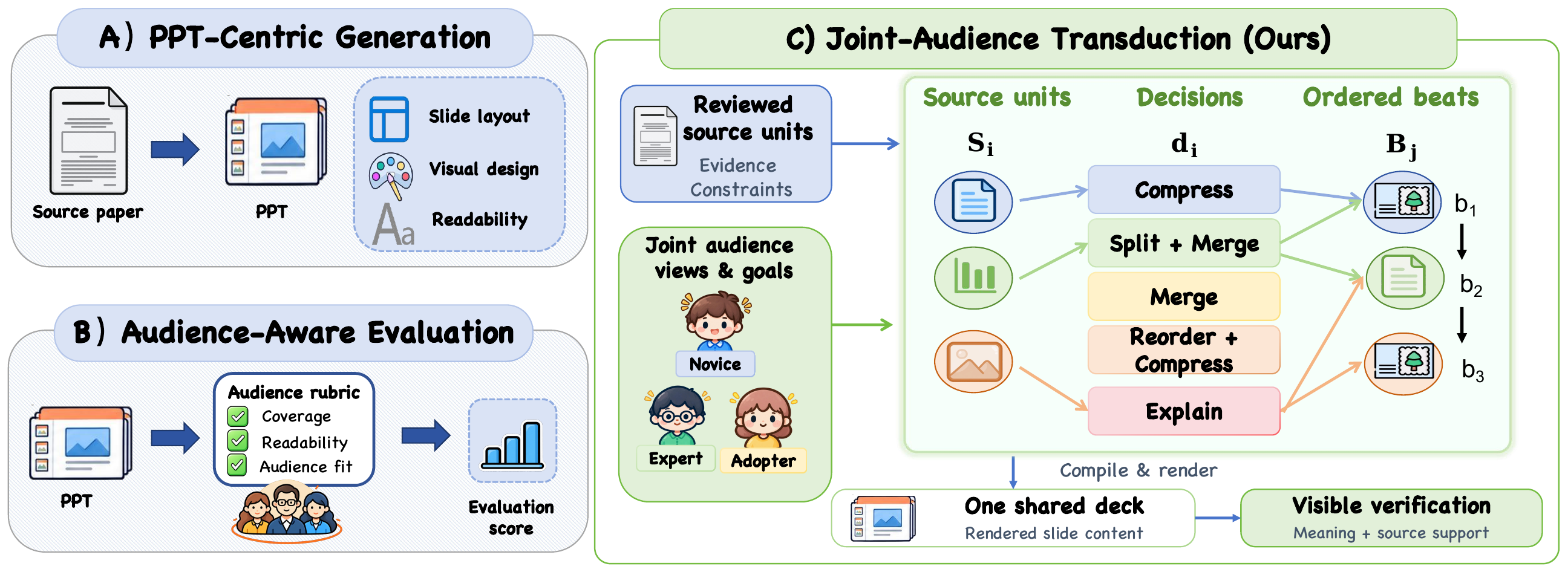}
  \caption{\textbf{Conceptual comparison of design emphases.}
  (A) PPT-centric generation, (B) audience-aware evaluation, and (C) our
  source--decision--beat planning with visible verification. These emphases
  are not mutually exclusive; connected boxes instantiate decisions.}
  \label{fig:related_work}
\end{figure}

\paragraph{Automated Presentation Generation.}
Early paper-to-slide systems combine content selection with structured organization \citep{hu2013ppsgen,sun2021d2s}, while DOC2PPT integrates multimodal selection, paraphrasing, and layout prediction \citep{fu2022doc2ppt}. Recent approaches extend toward deck-level planning and iterative generation: EvoPresent combines storyline construction with aesthetic feedback, ArcDeck conditions outline revision on a global audience- and duration-level commitment, and DeepPresenter iterates from inspected manuscript states and rendered slides \citep{liu2025evopresent,ozden2026arcdeck,zheng2026deeppresenter}. Building on these advances, \method\ explicitly represents source-to-slide transformations, connecting each adaptation to its audience purpose and the scientific conditions it must preserve~\rev{(Figure~\ref{fig:related_work})}.

\paragraph{Audience-Aware Planning and Explanation.}
Audience modeling has long driven content and discourse decisions in language generation \citep{paris1988tailoring,moore1993planning}. In scientific presentations, Persona-Aware-D2S conditions topic planning and content selection on expertise and duration, while SlideTailor derives content preferences from example presentations \citep{mondal2024persona,zeng2026slidetailor}. As an evaluation benchmark, X+Slides measures audience-conditioned generation using source-grounded probes and audience-specific utility weights \citep{chen2026xslides}. \method\ instead coordinates heterogeneous listeners within one shared deck: their knowledge, comprehension goals, and potential misconceptions jointly inform content selection, explanation, and ordering under a common presentation budget. The internal planning views are distinct from the benchmark profiles and are not assumed to correspond one-to-one.

\paragraph{Evidence-Grounded Transformation and Verification.}
Attribute First, then Generate makes evidence selection part of content planning and realization \citep{slobodkin2024attribute}. In presentation generation, Auto-Slides verifies an existing plan against source content \citep{yang2026autoslides}, while ReDeck combines atomic editing, render-grounded feedback, and deck-level fidelity checks \citep{tian2026redeck}. Its initial-draft pipeline does not condition planning on an explicit model of audience knowledge or goals \citep[Appendix~A]{tian2026redeck}. \method\ checks the shared source interpretation and audience specification before narrative planning. Its executable transduction graph then binds transformations to evidence, preservation requirements, and presentation locations, supporting rendered-output checks of whether the intended meaning and scope are retained in visible slide content.

\section{Method}
\label{sec:method}

\subsection{Overview}
\label{sec:overview}

Given a paper $\mathcal P$, its visual assets $\mathcal V$, and a brief $q$
specifying purpose, language, audience, and slide/time budgets $(L,T)$,
\method\ generates one editable deck for three task-conditioned audience
views: \emph{Expert}, \emph{Novice}, and \emph{Adopter}. The goal is not to
produce three independent talks, but to execute one shared, source-grounded
transduction from paper meaning to an ordered presentation. The central
representation is an executable transduction graph: it specifies which source
meaning is transformed, by which operation, for which audience goal, in which
story beat, and with which conditions preserved. The selected graph is then
compiled into page contracts, traced to visible slide objects, and audited
after rendering.

\begin{figure}[t]
  \centering
  \includegraphics[width=\linewidth]{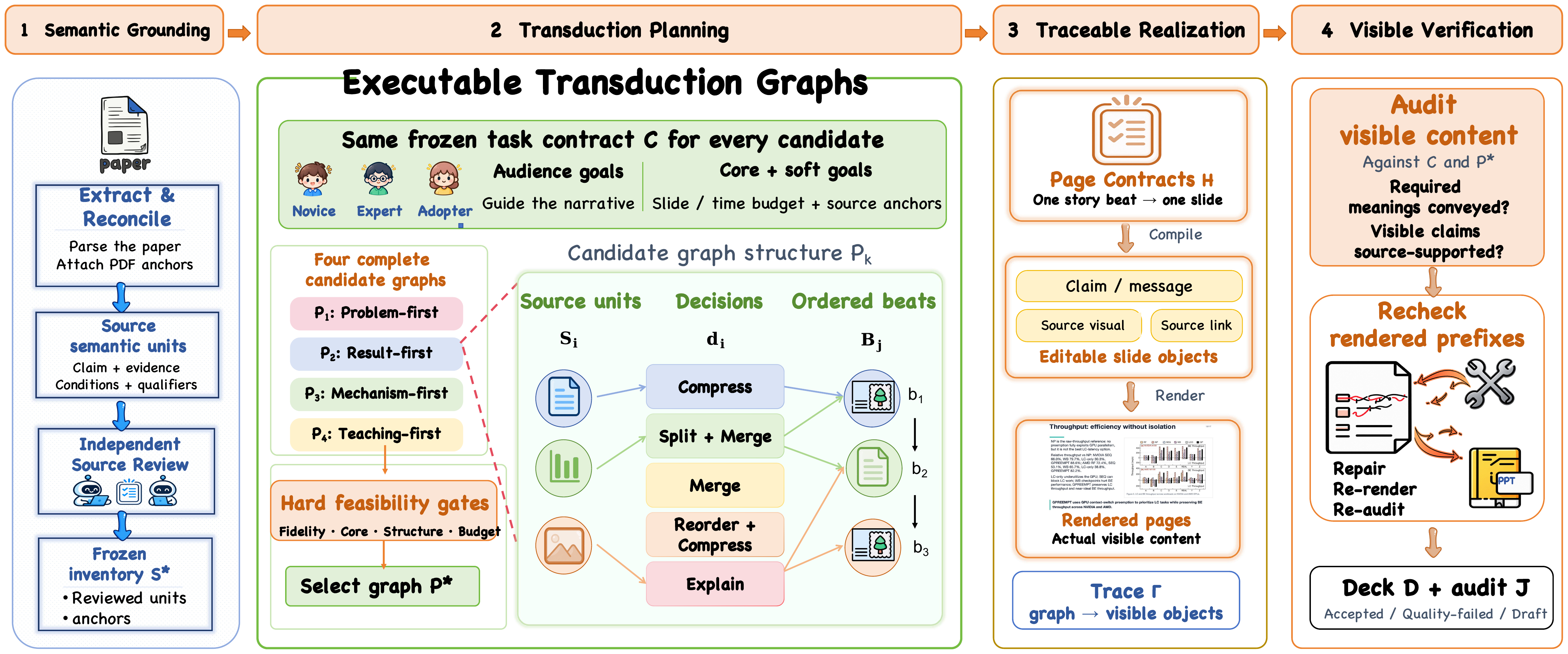}
  \caption{\textbf{Overview of \method.} Semantic grounding produces a
  reviewed source inventory and a frozen source--audience contract.
  Transduction planning constructs four complete executable graphs under the
  same contract, applies hard feasibility gates, and selects one graph using
  prefix-sensitive audience criteria. Traceable realization compiles each
  story beat into an editable slide and records a graph-to-object trace.
  Visible verification audits the rendered deck against the unchanged contract
  and selected graph. Bounded repair is restricted to page realization and is
  followed by re-rendering and re-auditing.}
  \label{fig:framework}
\end{figure}

Figure~\ref{fig:framework} summarizes the four stages from reviewed source
grounding and contract freezing to graph selection, traceable realization,
and visible verification. In the evaluated implementation, each ordered
story beat is compiled into one slide, so planned and rendered prefixes share
the same beat-level checkpoints.

\subsection{Semantic Grounding and the Frozen Task Contract}
\label{sec:preflight}

We first extract and reconcile source-anchored meanings from the paper and
its visual assets, associating each unit with source anchors, protected claim
attributes, and prerequisites. Evidence may be distributed across prose,
captions, tables, equations, and figures. An independent source review checks
these bindings against the original material before freezing the inventory
$\mathcal S^\star$; inclusion makes a unit available for transduction but does
not require its appearance in the final deck. The complete unit schema and
review protocol are provided in Supplementary Section~A.1.

We model the shared audience through three task-conditioned views,
$\mathcal A^\star=\{\text{Expert},\text{Novice},\text{Adopter}\}$. For each
view, $K_a$ denotes assumed knowledge, $G_a$ its goals, $M_a$ potential
misconceptions, and $w_{ag}$ goal weights; a goal $g$ is specified by an
intended understanding action $\phi_g$, a visible success signal $\sigma_g$,
and required source support $S_g\subseteq\mathcal S^\star$. \rev{Prior knowledge determines what needs explanation, while audience goals determine what deserves emphasis: expertise shapes information selection as well as explanatory detail~\citep{paris1988tailoring}, and X+Slides similarly distinguishes content depth from information needs~\citep[Sec.~4.1]{chen2026xslides}. Expert, Novice, and Adopter therefore represent three complementary needs: assessing technical contributions and evidence, understanding concepts and prerequisites, and evaluating conditions of use. These perspectives can overlap within one listener and do not form fixed expertise levels or an exhaustive audience taxonomy---for example, an expert may also be an adopter. Other audience compositions can be specified through $(K_a,G_a,M_a,w_{ag})$ in the contract without changing the underlying planning framework; in all cases, $K_a$ reflects assumed background rather than source support and cannot license claims absent from $\mathcal S^\star$.}

The reviewed source inventory and audience views are frozen into the task
contract
\begin{equation}
\mathcal C=(\mathcal S^\star,\mathcal A^\star,
G_{\mathrm{core}},G_{\mathrm{soft}},q,L,T),\qquad
G_{\mathrm{core}}\cap G_{\mathrm{soft}}=\varnothing.
\label{eq:contract}
\end{equation}
$G_{\mathrm{core}}$ contains source-supported scientific obligations required
for a faithful account; $G_{\mathrm{soft}}$ contains explanatory preferences
that may compete under the common budget. Every candidate receives the same
frozen contract: source fidelity and core coverage cannot be traded for
utility, one explanation may serve several views without duplication, and the
budgets $(L,T)$ remain fixed through realization and repair.

\subsection{Executable Transduction Graphs}
\label{sec:transduction}

The contract defines what must be preserved; the executable graph defines how
those meanings are transformed into a shared narrative. We construct four
complete candidates using problem-first, result-first, mechanism-first, and
teaching-first strategies:
\begin{equation}
\mathcal Q(\mathcal C)=\{P_k\}_{k=1}^{4},\qquad
P_k=(\mathcal S^\star,\mathcal D_k,\mathcal B_k,\mathcal E_k),
\label{eq:graph}
\end{equation}
where $\mathcal D_k$ is a set of transduction decisions, $\mathcal B_k$ is
an ordered sequence of story beats, and $\mathcal E_k$ contains explicit
source--decision--beat alignments. Candidates differ in coverage, expression,
and order, but not in the scientific meanings they are allowed to claim.

The graph's executable control unit is a decision
$d=(S_d,\boldsymbol o_d,B_d,G_d,M_d,\mathcal I_d)$, with
$\mathcal E_k\subseteq\mathcal S^\star\times\mathcal D_k\times\mathcal B_k$.
It binds a source scope, operations, destination beats, audience goals,
intended visible message $M_d$, and protected attributes inherited from
$\mathcal C$. Operations change communicative form rather than
source-supported content: omission requires a reason and cannot remove a core
obligation, merge preserves condition--claim--comparison bindings, and
explanation may expose prerequisites but may not add unsupported facts. The
complete operation restrictions are provided in Supplementary Sections~A.2 and~A.4.

\rev{For instance, if a reported gain over a baseline holds only under a specific setting $W$, the corresponding decision $d$ links the source evidence ($S_d$), target audience goal ($G_d$), and destination beat ($B_d$) while locking $W$ to the claim as a protected condition ($\mathcal I_d$). Consequently, compressing the takeaway or moving it to an earlier beat cannot silently strip $W$ from the comparison.}

The graph is closed in the sense that every source unit receives exactly one
disposition, including a reasoned omission; a retained decision may span
multiple beats. This is a completeness invariant, not a proof that the source
meaning or an omission is correct. The graph is executable because each
decision constrains generation before layout through its operation, purpose,
destination beats, intended message, and protected attributes.

For a retained decision and its complete planned or visible expression $Z_d$,
source fidelity requires
\begin{equation}
\mathrm{Faith}_{\mathrm{src}}(d,Z_d)\iff
\llbracket S_d\rrbracket\models\llbracket Z_d\rrbracket
\land
\Pi_{\mathcal I_d}(\llbracket S_d\rrbracket)
\equiv
\Pi_{\mathcal I_d}(\llbracket Z_d\rrbracket).
\label{eq:source_fidelity}
\end{equation}
Here $\llbracket\cdot\rrbracket$ denotes scientific meaning, $\models$
denotes source support, and $\Pi_{\mathcal I_d}$ selects protected attributes
and their claim--condition bindings. Each claim must be supported by the public
context available when it is presented; a later qualification cannot license
an earlier unsupported claim. A supported expression may nevertheless invite
an incorrect audience inference, which is handled as audience risk rather than
silently treated as a source-fidelity failure.

\subsection{Graph Feasibility and Audience-Conditioned Selection}
\label{sec:search}

The selected graph must first satisfy hard requirements. Independent PlanQE
reviews anonymized candidates against the original source and the contract,
retaining
\begin{equation}
\widehat{\mathcal F}(\mathcal C)=
\left\{P\in\mathcal Q(\mathcal C):
\begin{array}{l}
V_{\mathrm{fidelity}}(P;\mathcal C)=1,\quad
V_{\mathrm{core}}(P;\mathcal C)=1,\\
V_{\mathrm{struct}}(P;\mathcal C)=1,\quad
V_{\mathrm{budget}}(P;\mathcal C)=1
\end{array}\right\},
\label{eq:feasible}
\end{equation}
where $V_{\mathrm{budget}}=1$ requires
$n_{\mathrm{slides}}(P)\leq L$ and $\sum_j t_j(P)\leq T$. These gates
check source fidelity, core coverage, ownership and prerequisites, structure,
and budget. In particular, $V_{\mathrm{fidelity}}$ checks each visible claim
at the prefix where it is presented, requiring its necessary scope and
claim--condition binding to be available at that point; the complete
decision-level check then verifies the protected attributes of $Z_d$. They
are hard exclusions: high audience utility cannot rescue a candidate that
fails one of them.
\rev{If the passing pool is empty, the system returns no feasible candidate.}

\rev{Because $V_{\mathrm{fidelity}}$ pinpoints both the offending beat and the missing condition (such as $W$), its diagnostic output can also guide pre-selection plan revision (Section~\ref{sec:ablations}): the planner either introduces $W$ in an earlier beat or qualifies the comparison in place, and the revised graph enters the feasible pool $\widehat{\mathcal F}(\mathcal C)$ only if it passes every hard gate in Eq.~\eqref{eq:feasible}.}

Among passing graphs, selection is part of graph planning and is sensitive to
the order in which a graph exposes its content. For $n_P=|\mathcal B(P)|$, let
$\widehat x_j=\operatorname{Expose}(P,j)$ contain only the text, visual
evidence, and qualifications committed for beat $j$, excluding future beats,
internal rationales, and evaluation references, and let
$\widehat X_{\leq j}(P)=(\widehat x_1,\ldots,\widehat x_j)$ be the cumulative
public prefix. A configured evaluator estimates, for each audience view and goal,
\begin{equation}
(\widehat r_{agj},\widehat u_{agj})=
\operatorname{PrefixEval}_{\vartheta}
\left(K_a,\widehat X_{\leq j}(P);
\phi_g,\sigma_g,M_a,S_g\right),
\label{eq:prefix_eval}
\end{equation}
where $\widehat r_{agj}$ is the risk that the visible prefix induces a
source-inconsistent inference, and $\widehat u_{agj}$ is support for the
intended goal. The risk score concerns an incorrect inference, not merely
incomplete understanding; the latter lowers attainment without automatically
counting as risk. The arguments after the semicolon are scoring criteria, not
information shown to the audience, and content present only there earns no
credit. These are direct surrogate judgments, not measurements of human
comprehension or a simulated listener state.

Let $\mathcal J_g(P)$ contain every checkpoint from the first public content
relevant to $g$ through the complete narrative. Terminal attainment is
$\widehat u_{ag}(P)=\widehat u_{ag,n_P}(P)$ for represented goals and zero
otherwise, with $\widehat r_{agj},\widehat u_{agj}\in[0,1]$. We aggregate
graph-level risk and attainment as
\begin{equation}
\begin{aligned}
\widehat R_a(P)&=\sum_{g\in G_a}w_{ag}
\max_{j\in\mathcal J_g(P)}\widehat r_{agj}(P),\\
\widehat U_a(P)&=\sum_{g\in G_a}w_{ag}\widehat u_{ag}(P),
\qquad w_{ag}\geq0,\quad\sum_{g\in G_a}w_{ag}=1.
\end{aligned}
\label{eq:risk_utility}
\end{equation}
Risk preserves the highest goal-specific risk encountered during the story,
whereas attainment is evaluated after the complete prefix is public. We use
$\max\varnothing=0$ for a goal with no relevant public content and set its
attainment to zero; missing core content remains a hard failure.

We first control the worst audience view and then optimize attainment within a
pre-specified risk-tolerance band:
\begin{equation}
\begin{aligned}
R(P)&=\max_{a\in\mathcal A^\star}\widehat R_a(P),\qquad
R_{\min}=\min_{P\in\widehat{\mathcal F}(\mathcal C)}R(P),\\
\mathcal F_\epsilon(\mathcal C)&=
\{P\in\widehat{\mathcal F}(\mathcal C):R(P)\leq R_{\min}+\epsilon\},\\
P^\star&\in\operatorname*{arg\,max}^{\mathrm{lex}}_{P\in\mathcal F_\epsilon(\mathcal C)}
\left(\overline U(P),\min_a\widehat U_a(P),-\operatorname{id}(P)\right),
\end{aligned}
\label{eq:selection}
\end{equation}
where $\overline U(P)=|\mathcal A^\star|^{-1}\sum_a\widehat U_a(P)$ and
\rev{$\epsilon\geq0$ is a pre-specified tolerance on surrogate risk scores.} Prefix-sensitive joint-audience selection is a
decision rule over executable graphs, not a separate generation stage.

\rev{To isolate the role of prefix risk in Section~\ref{sec:ablations}, we compare this prefix-sensitive selector (\textbf{G-P}, Eq.~\eqref{eq:selection}) against a terminal-only graph variant (\textbf{G-T}) that ranks the same feasible pool $\widehat{\mathcal F}(\mathcal C)$ directly by final audience utility without the $\mathcal F_\epsilon(\mathcal C)$ risk filter.}

\paragraph{Concrete selection example.}
\rev{Returning to the comparison valid only under setting $W$, suppose its evaluation metric is unfamiliar to some listeners.} Two
candidates can both preserve \rev{$W$}, the same scientific obligations, and the same
slide/time budget while exposing that material in different orders. A
result-first candidate can show the qualified finding before a short mechanism
explanation; a teaching-first candidate can expose the metric and prerequisite
before showing the same finding. Both pass source-fidelity and core-coverage
gates, so neither is intrinsically more truthful. Their public prefixes still
differ: the former may support an immediate comparison while leaving the
quantity underdefined, whereas the latter can reduce that inference risk while
\rev{delaying the first presentation of the main finding.} Equation~\eqref{eq:selection} therefore
compares their worst observed prefix risk first and their completed goal
attainment only within the allowed tolerance band. If a candidate exposed the
finding before making \rev{$W$} available, it would fail the prefix fidelity gate and
be removed, rather than receiving only a larger soft risk score. \rev{This
example illustrates why exposition order remains consequential even after all hard checks pass.}

\subsection{Traceable Realization and Visible Verification}
\label{sec:realization}

The selected graph is compiled into page contracts
$\mathcal H=\{h_j\}_{j=1}^{n_{P^\star}}$. Each $h_j$ specifies the central
message, source alignments, audience goals, required visual evidence, and
protected conditions for one story beat. Compilation produces an editable
deck and a trace
\begin{equation}
(D,\Gamma)=\operatorname{Compile}(P^\star,\mathcal H),
\qquad
\Gamma\subseteq\mathcal E(P^\star)\times\mathcal O_{\mathrm{vis}}(D),
\label{eq:trace}
\end{equation}
linking graph commitments to editable and rendered objects and their spatial
extents. The trace identifies where a decision is realized; it does not by
itself prove that the intended meaning is visible or correctly conveyed.

Independent rendered-output review checks the selected graph in both directions:
\begin{equation}
\begin{aligned}
\operatorname{Required}(P^\star)&\subseteq\operatorname{Conveyed}(D),\\
\operatorname{SciClaims}_{\mathrm{vis}}(D)&\subseteq
\operatorname{Supported}(\mathcal C).
\end{aligned}
\label{eq:visible_contract}
\end{equation}
Here $\operatorname{Required}(P^\star)$ comprises core meanings, necessary
qualifications, and selected visible commitments, not full attainment of
every soft goal. The audit checks all visible scientific claims, including
untraced ones, at their rendered prefixes; necessary scope and
claim--condition bindings must be visible when each claim appears. Non-visible
content cannot satisfy these obligations\rev{: for the comparison valid only under setting $W$, $W$ must remain legibly rendered in the prefix where the result first appears, rather than left in metadata or clipped during layout.} Recomputed audience scores guide
diagnosis and repair, but do not independently determine acceptance.

Bounded repair changes only page realization, preserving the inventory,
contract, selected graph, ownership, and beat order. Each repair is followed
by complete re-rendering and independent re-auditing; defects requiring graph
changes require replanning or failure. %
\rev{Acceptance requires satisfying both conditions in Eq.~\eqref{eq:visible_contract}, meeting the final slide and time budgets, and passing all required hard checks on the final artifact.} Detailed repair
permissions and terminal states are provided in Supplementary Section~A.5.

\section{Experiments}
\label{sec:experiments}

\rev{We evaluate complete systems on ArcBench and Academic50, assess baseline alignment under joint-audience instructions and a secondary generator, and isolate the effects of candidate selection, graph representation, and gate-guided revision.}

\subsection{Experimental setup and metrics}
\label{sec:data}
\label{sec:metrics}

\paragraph{Data and information access.}
\rev{The primary} ArcBench \rev{evaluation} compares seven automated systems on the same 100 papers, with no
exclusions from this common set~\citep{ozden2026arcdeck}. Academic50 is our
local academic subset of X+Slides: 50 papers with 5,089 source-grounded
probes, evaluated for specialists, learners, and decision makers
\citep{chen2026xslides}. Each paper produces one shared deck evaluated under
all three profiles. We aggregate profiles within each paper before computing
macro summaries, rather than treating the 150 profile observations as
independent papers. Probe questions, answers, probe-level evidence, utility
weights, and reference slides are excluded from generation, selection, and
repair. Public profile descriptions are permitted; internal goals are derived
from the source and brief, not the evaluation bank.

\paragraph{Generation and comparability.}
\rev{The primary runs use GPT-5.5 for generation.} \method\ uses a fixed generation configuration with high reasoning effort, a 15-minute
talk budget, a preferred 16--20 slides, and a 24-slide ceiling unless the
task specifies otherwise. We compare against ArcDeck, DeepPresenter, DeepSlides, EvoPresent,
MemSlides, and SlideGen~\citep{ozden2026arcdeck,zheng2026deeppresenter,cui2026deepslides,liu2025evopresent,jin2026memslides,liang2025slidegen}.
\rev{In the primary runs, these six baselines use a researcher-oriented brief on ArcBench (20-minute talk, 16:9 format, open slide count) and retain their native audience, duration, and slide-count defaults on Academic50. Because ArcDeck exposes a dedicated global audience interface, we additionally evaluate \textbf{ArcDeck-Joint} with the combined Expert/Novice/Adopter description and a 20-slide, 20-minute target across all 100 ArcBench and 50 Academic50 papers. Supplementary Section~F.1 reports the audience prompts, realized slide counts, and Academic50 duration estimates, distinguishing requested budgets from actual outputs.}

\paragraph{Implementation details.}
Within each benchmark, the source inventory, audience brief, and slide/time
contract are held fixed for the evaluated system. \method\ uses the fixed
high-reasoning configuration above, four complete planning strategies, the
same hard gates and prefix-sensitive selector, and the same renderer and
visible re-audit protocol \rev{across the full-system benchmark runs. Each controlled comparison in Section~\ref{sec:ablations} likewise holds the source inventory, audience contract, generation model, renderer, and evaluator fixed across its compared variants, and each run logs its prompt version, score anchors, evaluator settings, and selection record.}

\paragraph{Metrics.}
ArcBench Judge assesses technical-detail density (TQ), narrative ordering
(NF), visual layout (VL), and whether visuals carry scientific content (VT).
Quiz measures source-information recovery through Story, Visuals, Hard, and
Depth. Both report 0--100 scores; their means average all four dimensions.
Missing slide information counts as an incorrect quiz answer. ROUGE-L measures
sequence overlap with the source on a separate $\times10^3$ scale, not factual
correctness.

For Academic50, let $w_i^a$ be probe $i$'s utility for profile $a$ and
$r_i(D)\in\{0,1\}$ its answerability from deck $D$. For applicable probes
$I_a=\{i:w_i^a\geq\theta\}$,
\begin{equation}
 U_a(D)=\sum_{i\in I_a}w_i^a r_i(D),\qquad
 \operatorname{Cov}_a(D)=\frac{U_a(D)}{\sum_{i\in I_a}w_i^a}.
 \label{eq:coverage}
\end{equation}
\rev{When no probe meets the threshold for a profile, its coverage is flagged as undefined for comparative aggregation (Supplementary Section~B.2).} The reported scoring protocol uses $\theta=0.7$. \rev{E/slide and E/time}
divide recovered utility by slide count and estimated duration, respectively,
where $N_{\rm time}(D)=0.25N_{\rm slides}+N_{\rm words}/130$ minutes; this is
neither allocated nor measured talk time. Correctness $c(D)\in[0,1]$
independently assesses extracted claims and is reused across profiles.
\rev{Safe E/time} equals $c(D)U_a(D)/N_{\rm time}(D)$ per deck and profile before
aggregation, not the product of macro-average efficiency and correctness.
\rev{Supplementary Sections~B.2 and~B.4 describe scoring and missing outcomes.}

\subsection{Main results on ArcBench}
\label{sec:arcbench}

\begin{table*}[t]
 \caption{Full ArcBench results on the same 100 papers. Judge reports technical-detail density (TQ), narrative ordering (NF), visual layout (VL), visual content (VT), and their mean; Quiz reports Story, Visuals, Hard, Depth, and their mean. ROUGE-L is scaled by $10^3$. The author reference is excluded from ranking. Bold and underline mark the best and second-best automated values per column.}
 \label{tab:arcbench}
 \centering
 \small
 \setlength{\tabcolsep}{3.2pt}
 \begin{tabular}{@{}l*{11}{r}@{}}
 \toprule
 & \multicolumn{5}{c}{Judge} & \multicolumn{5}{c}{Quiz} & \multicolumn{1}{c}{ROUGE-L} \\
 \cmidrule(lr){2-6} \cmidrule(lr){7-11} \cmidrule(lr){12-12}
 Method & TQ & NF & VL & VT & Mean & Story & Visuals & Hard & Depth & Mean & $\times10^3$ \\
 \midrule
 \textit{Author reference} & 31.7 & 46.2 & 80.5 & 92.0 & 62.6 & -- & -- & -- & -- & -- & -- \\
 \midrule
 DeepPresenter & \underline{70.6} & \underline{63.6} & 79.2 & 86.1 & \underline{74.9} & 92.7 & 76.9 & \underline{69.7} & \underline{71.2} & \underline{77.6} & \underline{67.4} \\
 MemSlides & 65.7 & 56.2 & 71.9 & \underline{88.8} & 70.7 & 79.5 & 75.6 & 46.2 & 50.0 & 62.8 & \textbf{69.2} \\
 SlideGen & 42.8 & 46.6 & 74.8 & 87.8 & 63.0 & 87.1 & \textbf{85.8} & 51.1 & 54.3 & 69.6 & 52.4 \\
 DeepSlides & 50.7 & 57.2 & 65.5 & 71.8 & 61.3 & 91.3 & 61.8 & 62.3 & 61.7 & 69.3 & 55.1 \\
 ArcDeck & 29.1 & 43.2 & \underline{85.5} & 85.9 & 60.9 & \underline{92.9} & 83.2 & 56.2 & 55.5 & 72.0 & 54.9 \\
 EvoPresent & 20.6 & 38.0 & 69.6 & 23.2 & 37.9 & 81.1 & 25.4 & 66.8 & 55.2 & 57.1 & 21.1 \\
 \midrule
 \textbf{AudienceDeck} & \textbf{83.9} & \textbf{79.7} & \textbf{93.7} & \textbf{89.3} & \textbf{86.6} & \textbf{94.2} & \underline{83.7} & \textbf{77.9} & \textbf{79.3} & \textbf{83.8} & 60.5 \\
 \bottomrule
 \end{tabular}
\end{table*}

\method\ achieves the highest Judge-Mean and Quiz-Mean, 86.6 and 83.8,
compared with 74.9 and 77.6 for DeepPresenter (Table~\ref{tab:arcbench}).
\rev{Supplementary Table~3 reports paired differences across all ten analyzed metrics;} Quiz penalizes both omission and misstatement, so the mean improvement is not a blanket guarantee of factual correctness.

The advantage is not uniform: Visuals is below SlideGen (83.7 versus 85.8),
and ROUGE-L is below MemSlides (60.5 versus 69.2)\rev{; Supplementary Section~C.2 details the author-reference comparison.
Across the 100 papers, \method\ outperforms DeepPresenter on Judge-Mean for 90 papers, ties on one, and trails on nine.}
The paired analysis gives gains over DeepPresenter of $+11.74$ in Judge-Mean
(pointwise 95\% CI $[10.03,13.45]$) and $+6.16$ in Quiz-Mean
($[4.19,8.15]$), both with Holm-adjusted $p<0.001$ after correction over 60 underlying
pairwise comparisons (six baselines $\times$ ten reported metrics). \rev{The pointwise intervals for VT and Visuals include zero, leaving both differences statistically unresolved rather than equivalent.} These
intervals quantify between-paper variation conditional on frozen scores, not
new generation or judge runs.

\subsection{Main results on Academic50}
\label{sec:academic50}

\begin{table}[t]
 \caption{Academic50 macro results on 50 papers. Cov. is three-profile macro coverage; E/slide and E/time are recovered utility efficiencies; Corr. is claim correctness; Safe E/time is correctness-discounted time efficiency. Values are rounded to three decimals; bold and underline mark the best and second-best values.}
 \label{tab:academic50}
 \centering
 \small
 \setlength{\tabcolsep}{9pt}
 \begin{tabular}{@{}lrrrrr@{}}
 \toprule
 System & Cov. & E/slide & E/time & Corr. & Safe E/time \\
 \midrule
 SlideGen & \underline{0.661} & 0.613 & 1.114 & 0.931 & 1.038 \\
 DeepPresenter & 0.632 & \textbf{1.925} & \textbf{2.025} & \underline{0.939} & \underline{1.916} \\
 EvoPresent & 0.618 & \underline{1.634} & 1.670 & 0.872 & 1.464 \\
 ArcDeck & 0.602 & 1.416 & 1.967 & 0.898 & 1.767 \\
 DeepSlides & 0.518 & 1.455 & 1.584 & 0.831 & 1.328 \\
 MemSlides & 0.396 & 1.203 & 1.184 & 0.848 & 1.034 \\
 \midrule
 \textbf{AudienceDeck} & \textbf{0.781} & 1.587 & \underline{2.015} & \textbf{0.974} & \textbf{1.960} \\
 \bottomrule
 \end{tabular}
\end{table}

\method\ has the highest macro-average coverage (0.7811) and correctness
(0.9744), exceeding \rev{the strongest primary baselines} by 0.1205 and
0.0351. Coverage leads in all three profiles, so the macro advantage is not
driven by only one audience. Broader recovery is accompanied by higher
rubric-scored claim correctness (Table~\ref{tab:academic50}).

\rev{Across profiles (Supplementary Table~2), the coverage gain over the strongest primary baseline is largest for specialists at 17.6 percentage points ($0.715$ vs.\ $0.539$), followed by decision makers at 11.2 points ($0.827$ vs.\ $0.715$) and learners at 7.5 points ($0.802$ vs.\ $0.727$). All three profiles are evaluated on the same shared deck rather than separately tailored talks; these benchmark profiles serve as an external result decomposition rather than a one-to-one counterpart to the internal Expert--Novice--Adopter views.}

\rev{Higher coverage entails profile-level efficiency trade-offs: averaging across profiles in Table~\ref{tab:academic50}, \method\ ranks first in Safe E/time, second in E/time, and third in E/slide, leading both time-based measures for specialists while ArcDeck or DeepPresenter scores higher on them for learners and decision makers. Academic50 comparisons remain descriptive.}

\subsection{\rev{Audience alignment and cross-generator generalization}}
\label{sec:alignment_crossmodel}

\paragraph{\rev{Joint-audience ArcDeck comparison.}}
\rev{Table~\ref{tab:arcdeck-joint} compares ArcDeck under its original and joint-audience configurations with the primary \method\ submission results across all 100 ArcBench and 50 Academic50 papers. Supplying the combined Expert/Novice/Adopter prompt raises ArcDeck's ArcBench Judge-Mean and Quiz-Mean from 60.9/72.0 to 67.6/82.2, narrowing \method's Judge lead from 25.7 to 19.0 points and its Quiz lead from 11.8 to 1.6 points. \method\ remains higher on all five aggregate metrics---including a 7.39-percentage-point lead in Academic50 coverage alongside higher correctness and Safe E/time. Realized output lengths still differ across configurations (Supplementary Table~11).}

\begin{table}[!htbp]
  \centering
  \begin{revisionblock}
  \caption{ArcDeck under its original settings and with joint-audience instructions (ArcDeck-Joint), compared with the primary \method\ results across all 100 ArcBench and 50 Academic50 papers. ArcBench means are on the 0--100 scale; Academic50 coverage and correctness are percentages; Safe E/time is correctness-discounted utility per estimated minute (original ArcDeck values follow Table~\ref{tab:academic50}'s three-decimal rounding).}
  \label{tab:arcdeck-joint}
  \small
  \setlength{\tabcolsep}{5pt}
  \begin{tabular}{@{}llrrr@{}}
    \toprule
    Benchmark & Metric & ArcDeck & ArcDeck-Joint & AudienceDeck \\
    \midrule
    ArcBench & Judge-Mean & 60.9 & 67.6 & \textbf{86.6} \\
             & Quiz-Mean  & 72.0 & 82.2 & \textbf{83.8} \\
    \midrule
    Academic50 & Coverage (\%) & 60.2 & 70.72 & \textbf{78.11} \\
               & Correctness (\%) & 89.8 & 95.83 & \textbf{97.44} \\
               & Safe E/time & 1.767 & 1.7649 & \textbf{1.9604} \\
    \bottomrule
  \end{tabular}\par
  \end{revisionblock}
\end{table}

\paragraph{\rev{Results with Gemini-3.8-Flash.}}
\rev{To test generalizability across generators, we also evaluate six systems using Gemini-3.8-Flash (Supplementary Tables~9 and~10). On the 100 ArcBench papers scored with GPT-5.5, \method\ reaches 88.10 on Judge-Mean and 84.58 on Quiz-Mean versus 78.14 and 84.19 for DeepPresenter, yielding a larger margin on Judge-Mean ($+9.96$) than on Quiz-Mean ($+0.39$). On X+Slides (50 decks per system scored with Gemini-3-Flash-Preview, with \method\ evaluated in a separate 50-deck run from the shared five-baseline batch), \method\ achieves the highest coverage (89.59\%) and claim correctness (88.75\%) across the six evaluated systems.}

\subsection{Controlled ablation}
\label{sec:ablations}

\rev{We examine component contributions through three complementary controlled evaluations covering candidate selection with coverage-guided revision, graph representation with prefix-sensitive selection, and prefix-gate-guided revision.}

\paragraph{\rev{Candidate selection and coverage-guided revision.}}
\rev{We report a reduced $2\times2$ comparison over plan selection ($S$) and
coverage enforcement ($C$) across the same five ArcBench papers (Table~\ref{tab:ablations}). All four arms share the frozen source inventory, audience contract, generation model, schema and reference validation, slide-count bounds, first-render realization, and evaluation protocol. $S0$ fixes the problem-first plan, whereas $S1$ adopts the plan chosen by an independent role-separated selection judge, revising it once and re-evaluating if needed. $C0$ records coverage shortfalls and proceeds without revision, whereas $C1$ requires coverage-guided revision and re-verification across required content, selected soft-coverage items, and source-coverage breadth before final realization. Neither condition alters the frozen source contract; $S1C1$ is the complete-control variant within this reduced protocol, distinct from the full production pipeline.}

\begin{table}[h]
  \caption{Reduced $2\times2$ comparison. Each arm has 5/5 scored papers \rev{across the same five ArcBench papers} under shared source, model, rendering, and evaluation conditions. Judge-Mean and Quiz-Mean retain their four-dimensional definitions; only Hard and Depth are shown separately. Bold denotes the best value.}
  \label{tab:ablations}
  \centering
  \small
  \setlength{\tabcolsep}{8pt}
  \begin{tabular}{@{}lrrrr@{}}
    \toprule
    Arm & Judge-Mean & Quiz-Mean & Hard & Depth \\
    \midrule
    $S0C0$ & \rev{88.17} & \rev{87.33} & \rev{78.40} & \rev{80.00} \\
    $S0C1$ & \rev{\textbf{90.83}} & \rev{\textbf{88.60}} & \rev{80.53} & \rev{83.20} \\
    $S1C0$ & \rev{85.17} & \rev{\textbf{88.60}} & \rev{80.80} & \rev{\textbf{84.27}} \\
    $S1C1$ & \rev{90.00} & \rev{88.13} & \rev{\textbf{83.20}} & \rev{\textbf{84.27}} \\
    \bottomrule
  \end{tabular}
\end{table}

\rev{Across the five matched papers, $S1C1$ achieves the highest Quiz-Hard score (83.20), improving on $S0C0$ (78.40) on every paper. $S1C1$ also improves Judge-Mean by 1.83 points and Quiz-Mean by 0.80 points over $S0C0$, and ties $S1C0$ for the highest Quiz-Depth score (84.27). $S0C1$ achieves the highest Judge-Mean (90.83) and ties $S1C0$ for the highest Quiz-Mean (88.60). Supplementary Tables~4 and~5 report all component scores.}

\paragraph{\rev{Graph representation and prefix-sensitive selection.}}
\rev{In a separate ablation of three updated variants on a stratified 28-paper ArcBench subset (Supplementary Section~F.2), we hold the source inventory, audience contract, four narrative strategies, GPT-5.5 backbone, and renderer constant (Table~\ref{tab:graph-prefix}). O-T uses a structured outline that retains the same audience goals without explicit source--decision--slide bindings, whereas G-T and G-P construct executable transduction graphs. All three variants share reviews of source fidelity, prefix-condition availability, core coverage, and prerequisite order based on per-slide visible content, and use the same slide-count, duration, and layout feasibility checks. Structural checks requiring explicit decisions and edges apply only to G-T and G-P; O-T retains per-slide source references and undergoes these shared checks directly as an outline. Comparing G-T against O-T under terminal selection directly isolates the graph representation: Judge-Mean rises from 86.64 to 87.92 ($+1.28$) and Quiz-Mean from 84.46 to 92.75 ($+8.29$), showing substantially stronger recovery of source information from the resulting decks.}

\begin{table}[!htbp]
  \centering
  \begin{revisionblock}
  \caption{Reported component comparison of representation and selection on 28 shared ArcBench papers. O-T and G-T use terminal utility. G-T and G-P select from the same feasible graph candidates.}
  \label{tab:graph-prefix}
  \small
  \setlength{\tabcolsep}{5pt}
  \begin{tabular}{@{}lllrr@{}}
    \toprule
    Variant & Representation & Selection rule & Judge-Mean & Quiz-Mean \\
    \midrule
    O-T & Structured outline & Terminal utility & 86.64 & 84.46 \\
    G-T & Transduction graph & Terminal utility & \textbf{87.92} & 92.75 \\
    G-P & Transduction graph & Prefix risk and terminal utility & 87.14 & \textbf{92.79} \\
    \bottomrule
  \end{tabular}\par
  \end{revisionblock}
\end{table}

\rev{Comparing G-P against G-T holds the feasible graph candidates fixed and changes only the selection rule (Eqs.~\eqref{eq:prefix_eval}--\eqref{eq:selection}). Because Judge and Quiz evaluate the completed deck, this comparison tests whether enforcing prefix-risk control sacrifices whole-deck quality: G-P reaches 87.14 on Judge-Mean and 92.79 on Quiz-Mean (close to G-T's 87.92 and 92.75), preserving terminal recovery while accounting for early inference risk (Supplementary Section~F.2).}

\paragraph{\rev{Revision guided by visible-prefix checks.}}
\rev{Separately, process evidence evaluates how prefix fidelity checks guide correction before candidate selection. Across 236 initial drafts, the prefix gate flags 133 for introducing conclusions before their necessary conditions, and 94 pass all gates after one revision. In a blinded model evaluation of 38 initial--revised pairs from 23 papers---where the judge inspects only visible text from the opening slides without version labels or gate decisions---judgments indicating premature conclusions fall by 2.18 percentage points in the paper-paired analysis (95\% interval $[0.94, 3.46]$), confirming that revised openings more reliably supply required conditions when claims first appear (Supplementary Section~F.3).}

\subsection{Scope and limitations}
\label{sec:limitations}

\rev{Our evaluation relies on automated benchmark scoring, and both benchmarks incorporate human evaluation: X+Slides reviews probe fidelity, audience-relevant importance, and duplication through combined human and agent evaluation~\citep{chen2026xslides}, and ArcDeck accompanies its automated metrics with a 25-participant ranking of content quality and narrative coherence~\citep{ozden2026arcdeck}. We have not, however, conducted a human study of our own, so whether the measured gains in information recovery translate into better listener comprehension and retention remains untested. A user study with listeners of varying prior knowledge is therefore a key next step.}

\section{Conclusion}
\label{sec:conclusion}

We presented \method\ as a joint-audience semantic transduction system for
turning a scientific source into one shared, audience-grounded presentation.
Its executable graphs keep adaptation decisions traceable to source evidence,
audience goals, claim scope, and slide locations. \rev{Across ArcBench and Academic50, \method\ outperforms native baselines and leads the joint-audience ArcDeck configuration across all five reported aggregate metrics. Controlled evaluations further show that explicit source--decision--beat bindings substantially improve information recovery under terminal selection, prefix-sensitive selection preserves terminal Quiz performance while accounting for early inference risk, and gate-guided revision reduces premature conclusions in the opening slides. Together, these results show how one shared presentation can retain source evidence and introduce the conditions that give it meaning.}

\section*{AI Use Statement}
\rev{Generative AI tools were used in two ways during the preparation of this manuscript: to polish writing, including grammar, wording, and LaTeX formatting, and to support retrieval and discovery, such as locating candidate related work. The authors reviewed all AI-assisted text, checked every cited work against its original source, and take full responsibility for the content, claims, and reported results. The large language models used as components of \method\ and as benchmark evaluators are described in Sections~\ref{sec:method} and~\ref{sec:experiments}.}

\bibliographystyle{iclr2027_conference}
\bibliography{references}

\clearpage
\raggedbottom
\renewcommand{\undertitle}{Supplementary Material}
\renewcommand{\headeright}{Supplementary Material}
\setcounter{section}{0}
\setcounter{subsection}{0}
\setcounter{table}{0}
\setcounter{figure}{0}
\setcounter{equation}{0}
\setcounter{algorithm}{0}
\setcounter{footnote}{0}
\renewcommand{\theHsection}{supp.\Alph{section}}
\renewcommand{\theHtable}{supp.\arabic{table}}
\renewcommand{\theHfigure}{supp.\arabic{figure}}
\renewcommand{\theHequation}{supp.\arabic{equation}}
\renewcommand{\theHalgorithm}{supp.\arabic{algorithm}}
\renewcommand{\theHfootnote}{supp.\arabic{footnote}}
\makeatletter
\global\let\@thanks\@empty
\let\thanks\origthanks
\let\maketitle\origmaketitle
\makeatother
\maketitle
\appendix
\section{Implementation and Semantic Contracts}
\label{app:implementation}

\rev{This appendix details the implementation of the contracts and graphs in Sections~3.2--3.5 of the main text, operationalizing those formal conditions through deterministic and model-assisted checks.}

\subsection{Source inventory and audience construction}
\label{app:source}

The implementation maintains a physical source index, source atoms, semantic
units, and atom dispositions. A unit records \texttt{canonical\_meaning},
\texttt{kind}, \texttt{source\_order}, one or more \texttt{source\_refs},
\texttt{fidelity\_atoms}, and prerequisite IDs. A physical reference may
identify a page, section path, text block, exact character span, equation, or
visual asset; a bounding box is optional. Protected attributes include
quantities, units, qualifiers, causal relations, comparisons, and terminology.
String preservation is supplemental and does not establish semantic support.

Source-only mapping may split one paragraph into distinct meanings and reconcile
a proposition across adjacent mapping batches. An independent disposition and
entailment pass checks the resulting inventory against the underlying source
before planning continues. %
\rev{Here ``independent'' refers to role-separated model review over a frozen record: the mapper or planner cannot approve its own omissions, and review outcomes are logged separately from the proposals they evaluate. Identified prerequisite links are verified against the complete inventory, and concrete review failures trigger at most two source-preserving revision rounds that are revalidated before freezing $\mathcal S^\star$.}

Audience construction separates proposals for priors, objectives, and
misconceptions, with each role considering all three views. Subsequent review
proposes a shared scope, grounds core obligations, and grounds optional goals.
Each goal records its basis (brief, public profile, or explicit inference),
initial state, profile relevance, desired understanding, support evidence, and
explanation need. Only accepted common scientific content enters
$G_{\mathrm{core}}$; confidence alone cannot make a goal a hard obligation.

\subsection{Restricted graph semantics and exact allocation}
\label{app:graph}

Each decision records source IDs, target beat IDs, coverage, structure, order,
and explanation fields, target modality, and audience rationale. Each edge
identifies one source unit, one decision, and one beat, together with the
intended message, rhetorical role, and speaking-time share. The evaluated
implementation imposes the following restrictions:
\begin{itemize}
\item Every source unit has one owning decision, including explicit
\textsc{Omit}; every visible beat has one non-omission owner. Reuse across
beats occurs inside one decision, not through overlapping ownership.
\item \textsc{None} maps one source to one beat. \textsc{Merge} maps at least
two sources to one beat. \textsc{Split} maps a decision's source subset to at
least two beats through sparse edges and assigns a role to each target beat.
The composite \textsc{Split+Merge} decision shown in main-text Figures~2 and~3 is also legal:
it records explicit merge groups among the source subset and explicit split targets in one owning
decision. Each source unit still has that one owner, and each visible beat still has one
non-omission owner; the composite label does not create overlapping ownership.
\item \textsc{Compress} resolves to one beat. A \textsc{Split+Merge} decision must satisfy
both the merge cardinality and split-edge/role checks above. Other arbitrary
merge--compress--split compositions remain outside the evaluated operation language.
\item \textsc{Reorder} requires a non-identity source-to-story permutation and
a reason. Beat prerequisites must point to earlier beats.
\item Every non-omission decision has source support. An \textsc{Add-Bridge}
operation may explain source-grounded concepts, but arbitrary external-knowledge
pages are not admitted. The evaluated modalities are editable text
and source visuals.
\end{itemize}

An omitted unit has no target beat or modality. Its proposal records a brief
reference, budget reason, and retained alternative decision IDs; a planner
cannot approve its own omission. An independent passing plan review authorizes
the omission for the specific inventory, contract, and candidate. Mandatory
units and required target support cannot be silently discarded.

\rev{Ownership thus guarantees accounting completeness across $\mathcal S^\star$, while PlanQE verifies semantic support and omission validity (Section~\ref{app:ranking}).}

\subsection{Plan review, prefix scoring, and ranking}
\label{app:ranking}

PlanQE reviews anonymized candidates against the source inventory and contract.
It checks scientific support, operation validity, core-target realization,
optional-goal observations, and the actual visible fields proposed for each
beat. Claims or source IDs present only in metadata do not establish
communication. Numerical claims are checked jointly with their metric, object,
unit, comparator, setting, and qualification. A passing split decision must
account for every source--beat edge, and every displayed assertion must remain
locally valid at its presentation prefix.

The planning projection is the object supplied to
$\operatorname{PrefixEval}$:
\begin{equation}
\widehat x_j=\operatorname{Expose}(P,j),
\qquad
\widehat X_{\leq j}(P)=(\widehat x_1,\ldots,\widehat x_j).
\label{eq:app_expose}
\end{equation}
It includes committed public text, source visuals, and visible
claim--condition bindings. It excludes internal intentions, future beats,
unshown protected attributes, source IDs, and evaluation answers. The evaluator
directly scores this projection using the fixed $K_a$, $M_a$, $S_g$, and
$\sigma_g$ as criteria; these references are not shown to the audience and do
not earn attainment credit. Scores are bounded in $[0,1]$. A missing goal has
zero terminal attainment and contributes zero prefix-risk by convention, while
missing core content fails the hard gate.

\rev{Under this scoring protocol, the evaluator consults source support, goals, and misconception definitions solely as reference criteria rather than treating them as content already communicated by the deck.} In particular, a source asset ID is not visual
evidence. The ID must resolve to the exact supplied image or crop selected by
the plan, and only that resolved region is included in the public projection;
other panels, captions, or source-page text are not silently exposed. Moreover,
$\operatorname{Expose}(P,j)$ is the public content of beat $j$, whereas
$\widehat X_{\leq j}(P)$ is the cumulative prefix scored at checkpoint $j$.

The following field-level example makes the boundary operational:
\begin{verbatim}
beat_id: b02
visible_text: ["Queue length falls under the workload."]
visible_visuals: [asset-p1-b9-crop-a]
visible_qualifications: ["reported workload and setting"]
internal_goals: [g_novice, g_adopter]     # excluded
source_ids: [unit-014, unit-021]          # trace only
\end{verbatim}
The asset reference is resolved before scoring to the pixels of
\texttt{asset-p1-b9-crop-a}; the source IDs remain in the lineage record
and are not audience-visible. The resulting trace is therefore
\[
\text{source unit}\;\rightarrow\;\text{decision/edge}\;\rightarrow\;
\text{beat public fields}\;\rightarrow\;\operatorname{Expose}(P,j)
\;\rightarrow\;\text{page contract}\;\rightarrow\;\Gamma.
\]

\rev{The outputs of $\operatorname{PrefixEval}$ are rubric-anchored surrogate scores in $[0,1]$, using a shared rubric and numerical encoding across Expert, Novice, and Adopter so that weighted sums and $\epsilon$-band comparisons remain well defined. Before evaluation, each run freezes the evaluator prompts, score anchors, model configuration, repetition protocol, normalized goal weights $w_{ag}$ (main-text Eq.~(6)), and risk tolerance $\epsilon$ in the run manifest alongside the candidate pool, hard-gate outcomes, prefix-risk scores, and selected graph.}

\rev{For each goal $g$, the first relevant checkpoint $j_g^0$ is the earliest beat whose public fields make a graph-committed textual or visual contribution to $g$; metadata-only references do not qualify. Accordingly, $\mathcal J_g(P)=\{j:j\geq j_g^0\}$ when such a beat exists and $\mathcal J_g(P)=\varnothing$ otherwise, preventing a goal from accruing credit before its first public evidence.}

\subsection{PlanQE decision matrix and operation mapping}
\label{app:planqe}

PlanQE has two layers. Deterministic checks are fail-closed and inspect IDs,
source-to-decision uniqueness, visible-beat ownership, prerequisite order,
operation cardinality, edge completeness, and slide/time budgets. Semantic
checks inspect source support, protected condition bindings, core realization,
omission reasons, and local prefix validity. The review record uses four
outcomes:
\begin{center}
\begin{tabular}{p{0.19\linewidth}p{0.27\linewidth}p{0.42\linewidth}}
\toprule
Outcome & Meaning & Candidate-pool action \\
\midrule
Pass & All required deterministic and semantic checks completed and passed & retain as feasible \\
Fail & A required check is completed and fails & exclude; record the failed check \\
Uncertain & A required semantic judgment cannot be resolved & exclude from feasible pool; record uncertainty \\
Incomplete & A required check was not executed or lacks evidence & exclude from feasible pool; do not call it a hard failure \\
\bottomrule
\end{tabular}
\end{center}
These are candidate-stage outcomes, not final deck states. Hence an incomplete
PlanQE review does not produce a \textsc{Draft} deck; it produces no feasible candidate
with an incomplete-review record. At the terminal artifact stage,
\textsc{QualityFailed} means an observed hard failure, whereas
\textsc{Draft} means required final checks remain incomplete and no hard failure
has been observed.

\rev{A failed prefix check identifies both the offending beat and the condition that must be visible when the claim appears. When pre-selection revision is enabled (Section~\ref{app:prefixrevision}), the planner uses this diagnostic feedback to revise the candidate, which enters the feasible pool only if it passes all required deterministic and semantic checks above.}

The public operations in the main text map to implementation fields as follows:
\begin{center}
\begin{tabular}{p{0.22\linewidth}p{0.30\linewidth}p{0.36\linewidth}}
\toprule
Main-text operation & Required implementation evidence & Restriction \\
\midrule
preserve & unchanged source--beat coverage and protected bindings & no unsupported addition \\
compress & one retained decision with reduced public expression & protected attributes remain bound \\
omit & explicit \textsc{Omit} decision and reason & never silently omit core content \\
split & sparse edges to at least two beats with roles & all edges remain accounted for \\
merge & at least two source units to one beat & constituent conditions remain bound \\
reorder & non-identity beat permutation plus reason & prerequisites still precede dependents \\
explain & restricted \textsc{Add-Bridge} or equivalent explanation field & source-grounded prerequisites only \\
\bottomrule
\end{tabular}
\end{center}
\rev{The implementation records explicit field values for each operation and rejects invalid combinations; in particular, a \textsc{Split+Merge} composite is accepted only when its merge groups, split targets, edge roles, and ownership constraints are all satisfied.}

\subsection{Traceable realization, repair, and acceptance}
\label{app:realization}

The page-contract schema records the beat ID, central message, source and
decision alignments, audience goals, required visual evidence, protected
conditions, and visible text fields. In the evaluated implementation one beat
is compiled to one slide. %
The compiler emits editable objects and a lineage
map connecting graph edges to object IDs, slide IDs, rendered bounding boxes,
and asset references \rev{so that downstream checks can locate each realized decision}.

\rev{The planning-time estimate $t_j(P)$ enters total planned duration $\sum_j t_j(P)$ once per beat regardless of how many source edges feed into it, and its configuration and post-repair check are logged in the run record. This internal budget estimate is separate from the Academic50 duration proxy ($0.25N_{\mathrm{slides}}+N_{\mathrm{words}}/130$ minutes) and from live speaking time.}

After rendering, the verifier checks both directions of
main-text Eq.~(9): required graph commitments must be conveyed,
and every visible scientific claim must be supported in its presentation-time
context. %
\rev{It also tracks whether rendering alters the planning-time risk or attainment scores; these post-render scores inform repair routing and reporting rather than acting as standalone rejection gates.}

Bounded repair may change only existing page implementation: wording,
typography, layout, object placement, or visibility. It cannot rewrite
$\mathcal S^\star$ or $\mathcal C$, alter $P^\star$, change source-to-decision
ownership, reorder beats, or modify the graph. In the evaluated local-repair
path, all pages with routed local issues are attempted once in parallel; a
repair is adopted only if compilation succeeds and the aggregate static
severity strictly improves without worsening any severity component. The
repair record stores attempted page IDs, successful page IDs, errors, and the
adoption decision. %
\rev{Unadopted patch attempts are logged separately while the original artifact is retained, so terminal acceptance depends solely on the hard checks of that retained deck, with audience diagnostics triggering repair only when linked to a local realization defect or visible-contract violation.} A defect requiring any graph or contract change requires a new
planning attempt or an explicitly failed artifact. The repaired deck is
rendered and independently re-audited as a new artifact.

The executable terminal-state logic is:
\begin{equation}
\operatorname{Accept}(D,J)=1\iff
\widehat V_{\mathrm{sup}}(D)=1\land
\widehat V_{\mathrm{req}}(D)=1\land
V_{\mathrm{budget}}(D)=1\land
V_{\mathrm{complete}}(J)=1.
\label{eq:app_accept}
\end{equation}
Here $\widehat V_{\mathrm{sup}}$ and $\widehat V_{\mathrm{req}}$ are the two
directions of main-text Eq.~(9); $V_{\mathrm{budget}}$ checks
the final slide and time limits, and $V_{\mathrm{complete}}$ requires every
hard check to have been completed on the final artifact. %
The state labels
below are applied to that retained final artifact\rev{; Algorithm~\ref{alg:audiencedeck} summarizes the complete procedure}.

\begin{algorithm}[t]
\caption{Executable joint-audience transduction}
\label{alg:audiencedeck}
\begin{algorithmic}[1]
\Require Paper $\mathcal P$, assets $\mathcal V$, brief $q$
\Ensure Typed result $(D,J,\textsc{State})$ or
$(\textsc{NoDeck},J,\textsc{Failure})$
\State $\mathcal S\gets\Call{ExtractReconcile}{\mathcal P,\mathcal V}$
\State $\mathcal S^\star\gets\Call{SourceReview}{\mathcal S;\mathcal P,\mathcal V}$
\If{$\mathcal S^\star$ is not independently validated}
  \State \Return $(\textsc{NoDeck},J_{\mathrm{source}},\textsc{SourceReviewFailure})$
\EndIf
\State $\mathcal A^\star\gets\Call{AudienceModel}{\mathcal S^\star,q}$
\State $\mathcal C\gets\Call{ReviewAndFreeze}{\mathcal S^\star,\mathcal A^\star,q}$
\If{$\mathcal C$ is not frozen and review-complete}
  \State \Return $(\textsc{NoDeck},J_{\mathrm{contract}},\textsc{ContractReviewFailure})$
\EndIf
\State $\widehat{\mathcal F}\gets\varnothing$
\For{each strategy $k\in\{\textsc{Problem},\textsc{Result},\textsc{Mechanism},\textsc{Teaching}\}$}
  \State $P_k\gets\Call{Propose}{\mathcal C,k}$
  \State $J_k\gets\Call{PlanQE}{P_k,\mathcal C;\mathcal P}$
  \State \rev{\textbf{if} pre-selection prefix revision is enabled and $J_k$ flags a prefix failure \textbf{then} revise $P_k$ and recompute $J_k\gets\Call{PlanQE}{P_k,\mathcal C;\mathcal P}$}
  \If{$J_k$ passes main-text Eq.~(4)}
    \State evaluate exposed prefixes and aggregate risk/attainment
    \State $\widehat{\mathcal F}\gets\widehat{\mathcal F}\cup\{P_k\}$
  \EndIf
\EndFor
\If{$\widehat{\mathcal F}=\varnothing$}
  \State \Return $(\textsc{NoDeck},J_{\mathrm{plan}},\textsc{NoFeasiblePlan})$
\EndIf
\State $P^\star\gets\Call{Select}{\widehat{\mathcal F};\epsilon}$ by main-text Eq.~(7)
\State $\mathcal H\gets\Call{PageContracts}{P^\star}$
\State $(D,\Gamma)\gets\Call{CompileRender}{P^\star,\mathcal H}$
\State $J\gets\Call{VerifyVisible}{D,\Gamma;P^\star,\mathcal C}$
\State $(D,\Gamma,J)\gets\Call{RepairRecheck}{D,\Gamma,J;P^\star,\mathcal C}$
\If{$\operatorname{Accept}(D,J)=1$}\State \Return $(D,J,\textsc{Accepted})$
\ElsIf{$J$ contains a failed hard check}\State \Return $(D,J,\textsc{QualityFailed})$
\Else\State \Return $(D,J,\textsc{Draft})$
\EndIf
\end{algorithmic}
\end{algorithm}

\subsection{Illustrative transformation}
\label{app:example}

Suppose a paper introduces an unfamiliar metric, a multi-step mechanism, and a
result table whose strongest comparison is valid only under setting \rev{$W$}. A
graph may split the mechanism into a concept beat and a process beat, while
merging the metric definition, experimental setting, and result into one
evidence beat with a qualified title, original visual, and brief explanation.
Expert can inspect the comparison, Novice can interpret the quantity, and
Adopter can identify applicability. A result-first candidate may introduce the
qualified finding before the mechanism; a teaching-first candidate may expose
the metric and prerequisites first. %
\rev{Both candidates satisfy the same contract $\mathcal C$ and budget while exposing prerequisites and evidence in different orders.}

\FloatBarrier
\section{Evaluation Details and Reporting Boundaries}
\label{app:evaluation}
\subsection{Academic50 selection and source provenance}
\label{app:data}
The local Academic50 subset selects all 50 released working examples whose metadata jointly specifies an academic paper and an academic research talk~\rev{(Table~\ref{tab:academic50-comp})}. The upstream snapshot is commit \texttt{c048abadb225631570ea7dd3a73ceb1f4e483f5f}. The versioned local manifest is \texttt{xslides\_academic50\_cases\_v2.jsonl}. Its SHA-256 is\par
 {\footnotesize\ttfamily 754b644a4df03805f30cc07acc902c0afde6d9250d035d9287fe319b95883bff}.

\begin{table}[h]
 \centering
 \caption{\rev{Composition of the 50-paper Academic50 subset drawn from X+Slides.}}
 \label{tab:academic50-comp}
 \begin{tabular}{lr}
 \toprule Domain & Papers \\\midrule
 Computer systems & 25\\
 Environmental science & 8\\
 Economics & 7\\
 Computer vision & 5\\
 Natural language processing & 5\\\midrule
 Total & 50\\
 Source-grounded probes & 5,089\\
 Utility-weight records per profile & 5,089\\
 Paper--profile evaluation rows & 150\\\bottomrule
 \end{tabular}
\end{table}
\rev{Forty-seven inputs are native PDFs, and the remaining three (cases 142, 145, and 149) use archival PDFs from PubMed Central rather than browser-printed HTML. Academic50 provides no reference decks and holds out the three profile weight vectors for evaluation; generation receives only the canonical PDF, extraction cache, public profile description, and presentation brief.}

\subsection{Benchmark metrics and visible evaluation}
\label{app:metrics}
\rev{Weighted coverage uses the applicable probe set in main-text Eq.~(10), with threshold $\theta$ configured explicitly because the upstream config file and function default differ. When a profile has no applicable probes, the upstream implementation returns zero; we retain that raw value in logs but treat the profile as undefined during comparative aggregation, recording the affected-profile count and effective denominator. Per-slide and per-word efficiencies place recovered utility rather than normalized coverage in the numerator, and we refer to the upstream \texttt{efficiency\_token} field as per-word efficiency because its denominator counts visible words rather than subword tokens.}

\rev{For claim correctness, atomic slide claims are extracted and checked against source evidence; rather than relying on implicit upstream defaults (such as an 80-claim cap and bounded retrieval), each run freezes the judge, prompt version, extraction and sampling rules, and retrieval settings in an evaluation record separate from the generation configuration.}

Official text-based recovery and image-based communication checks are reported separately. For rendered-only analysis, all actual pages must be available to the reviewer, with no silent image-count cap. Speaker notes, off-slide objects, internal source IDs, and planning metadata are excluded as answer evidence.

\rev{Held-out semantic recovery proceeds in two stages: first, a deck-only reader answers probes solely from the visible presentation without access to the source paper or reference answers; second, an independent comparator scores those responses against source-grounded targets. Source-aware production QA is used only during generation and repair, and evaluation targets never feed back into generation.}

\subsection{Native-default baselines and controlled comparisons}
\label{app:comparability}
The Academic50 campaign contains six open research systems: ArcDeck \citep{ozden2026arcdeck}, DeepPresenter \citep{zheng2026deeppresenter}, DeepSlides \citep{cui2026deepslides}, EvoPresent \citep{liu2025evopresent}, MemSlides \citep{jin2026memslides}, and SlideGen \citep{liang2025slidegen}. Each system is evaluated under its native configuration; the shared model name fixes one source of variation while extraction and deployment remain system-specific~\rev{(see Section~\ref{app:archive} for the standalone baseline reproduction archive)}.

\rev{The reduced $2\times2$ ablation fixes the source representation, audience information, page and time budgets, generation model, renderer, and evaluator, tracing each scored deck to its candidate plans, plan reviews, final selection, and coverage diagnostics. In a separate 28-paper ablation of updated variants, we vary either the narrative representation or the selection rule under a shared task specification (Section~\ref{app:componentprotocol}), while Section~\ref{app:prefixrevision} provides process evidence on prefix-gate-guided revision. Section~\ref{app:budgetreport} reports the audience instructions and realized output lengths across the full-benchmark runs, including the joint-audience ArcDeck baseline.}

\subsection{Failure handling, uncertainty, and cost}
Generated artifacts and quality acceptance are distinct outcomes. Failure categories include source extraction or interpretation, invalid plans, rejected scientific transformations, page realization, rendering, and incomplete evaluation. Completion is computed over the fixed 50-paper manifest; not-yet-attempted and infrastructure-interrupted cases are reported separately. Attempted-case completion may be provided as a secondary diagnostic.
\rev{Successful-output quality is reported alongside its denominator, while end-to-end recovered utility assigns zero to terminal no-output failures and flags evaluation-unknown cases separately.}

Paired bootstrap samples whole papers with all profile results preserved. Profile macro-averages and worst-profile summaries are computed on consistent matched support. Probe-level bootstrap would exaggerate the effective sample size for system comparisons. Correlated source, narrative, and profile outcomes motivate paper-level clustering. Cost accounting includes new calls, failures, review, and repair; reused extraction or model responses are identified separately. Generation time is measured from the first model request through artifact production and review, with preprocessing and cache costs reported separately.

\subsection{Human understanding study: proposed design}
\label{app:human}
\rev{While participant evaluation remains future work, a prospective user study should measure prior knowledge directly and recruit across the relevant knowledge range rather than treating occupational labels as proxies for expertise.} All conditions present the same scientific work under controlled exposure time, narration, and visual delivery. Within-paper comparisons can use randomized or counterbalanced assignment to avoid order effects and repeated exposure to answers.

Outcome questions should separately test conceptual explanation, comparison and evidence interpretation, qualification recognition, and application-boundary judgment. A delayed assessment can examine retention. Primary outcomes, exclusion criteria, recruitment, compensation, sample-size justification, and analysis must be specified before collection.
\rev{Rendered-deck surrogate scores can then be compared against observed human outcomes after institutional review and informed consent, without substituting for direct comprehension measurements.}

\FloatBarrier
\section{Extended Experimental Results}
\label{app:experiments}

\rev{This section reports the profile-level Academic50 breakdown, paired ArcBench statistics, and complete dimension-level scores for the reduced $2\times2$ ablation.}

\subsection{Academic50 profile breakdown}
\label{app:profiles}

The complete profile-level results underlying the macro summary in
main-text Table~2 are listed in~\rev{Table~\ref{tab:academic50-profiles}}. Coverage (C), \rev{E/time} (T), and
\rev{Safe E/time} (S) are reported for specialists, learners, and decision makers;
correctness is shared across profiles and is therefore reported only in the
macro table.

\begin{table}[t]
 \caption{Academic50 profile results on 50 papers. C, T, and S denote Coverage, \rev{E/time}, and \rev{Safe E/time}. Values are rounded to three decimals; bold and underline mark the best and second-best value within each profile.}
 \label{tab:academic50-profiles}
 \centering
 \small
 \setlength{\tabcolsep}{8pt}
 \begin{tabular}{@{}llrrr@{}}
 \toprule
 Profile & System & C & T & S \\
 \midrule
 Specialists & SlideGen & \underline{0.539} & 1.311 & 1.221 \\
 & DeepPresenter & 0.514 & \underline{2.399} & \underline{2.271} \\
 & EvoPresent & 0.487 & 1.879 & 1.641 \\
 & ArcDeck & 0.441 & 2.094 & 1.879 \\
 & DeepSlides & 0.377 & 1.678 & 1.388 \\
 & MemSlides & 0.288 & 1.318 & 1.140 \\
 & \textbf{AudienceDeck} & \textbf{0.715} & \textbf{2.604} & \textbf{2.535} \\
 \midrule
 Learners & SlideGen & \underline{0.727} & 1.202 & 1.119 \\
 & DeepPresenter & 0.705 & \underline{2.188} & \textbf{2.069} \\
 & EvoPresent & 0.700 & 1.880 & 1.649 \\
 & ArcDeck & 0.677 & \textbf{2.203} & \underline{1.978} \\
 & DeepSlides & 0.600 & 1.835 & 1.542 \\
 & MemSlides & 0.449 & 1.288 & 1.128 \\
 & \textbf{AudienceDeck} & \textbf{0.802} & 1.996 & 1.942 \\
 \midrule
 Decision makers & SlideGen & \underline{0.715} & 0.830 & 0.775 \\
 & DeepPresenter & 0.677 & \underline{1.489} & \underline{1.408} \\
 & EvoPresent & 0.666 & 1.252 & 1.101 \\
 & ArcDeck & 0.687 & \textbf{1.606} & \textbf{1.444} \\
 & DeepSlides & 0.577 & 1.240 & 1.054 \\
 & MemSlides & 0.452 & 0.945 & 0.833 \\
 & \textbf{AudienceDeck} & \textbf{0.827} & 1.445 & 1.404 \\
 \bottomrule
 \end{tabular}
\end{table}

\subsection{ArcBench paired statistics and reference analysis}
\label{app:statistics}

The paired analysis uses the same 100 papers as main-text Table~1, with
no exclusions from that shared set. Confidence intervals and tests quantify
between-paper variation conditional on frozen scores; they do not estimate
generation-seed or new-judge variability. Holm correction covers 60
precomputed pairwise comparisons: six baselines across ten reported metrics,
including the two aggregate means. The primary aggregate comparisons reported
in the main text use DeepPresenter as the fixed reference. For compact
dimension-level display,~\rev{Table~\ref{tab:arcbench-ci}} labels the highest-scoring automated baseline for each metric:
DeepPresenter for TQ, NF, Judge-Mean, Hard, Depth, and Quiz-Mean; ArcDeck for VL;
MemSlides for VT and ROUGE-L; and SlideGen for Visuals. %
\rev{Because each row selects its reference baseline from main-text Table~1, these per-metric rows serve as descriptive comparisons with pointwise rather than simultaneous confidence intervals.}

\begin{table}[t]
 \caption{Paired ArcBench differences between \method\ and the highest-scoring automated baseline for each metric ($n=100$). The primary aggregate comparisons use the fixed DeepPresenter reference. Intervals are pointwise 95\% confidence intervals; $p_{\rm Holm}$ adjusts the 60 precomputed pairwise comparisons. Positive differences favor \method. Asterisks denote $p_{\rm Holm}<0.05$, including the negative ROUGE-L difference.}
 \label{tab:arcbench-ci}
 \centering\footnotesize
 \setlength{\tabcolsep}{4pt}
 \begin{tabular}{@{}llrrr@{}}
 \toprule
 Metric & Baseline & $\Delta$ & 95\% CI & $p_{\rm Holm}$ \\
 \midrule
 TQ & DeepPresenter & $+13.33$ & $[10.57,16.10]$ & $<0.001^{*}$ \\
 NF & DeepPresenter & $+16.07$ & $[12.97,19.17]$ & $<0.001^{*}$ \\
 VL & ArcDeck & $+8.20$ & $[5.70,10.60]$ & $<0.001^{*}$ \\
 VT & MemSlides & $+0.43$ & $[-2.83,3.83]$ & $1.000$ \\
 Judge-Mean & DeepPresenter & $+11.74$ & $[10.03,13.45]$ & $<0.001^{*}$ \\
 Visuals & SlideGen & $-2.17$ & $[-4.67,0.29]$ & $0.764$ \\
 Hard & DeepPresenter & $+8.20$ & $[5.15,11.33]$ & $<0.001^{*}$ \\
 Depth & DeepPresenter & $+8.13$ & $[5.07,11.20]$ & $<0.001^{*}$ \\
 Quiz-Mean & DeepPresenter & $+6.16$ & $[4.19,8.15]$ & $<0.001^{*}$ \\
 ROUGE-L & MemSlides & $-8.66$ & $[-11.56,-5.63]$ & $<0.001^{*}$ \\
 \bottomrule
 \end{tabular}
\end{table}

The reported TQ, NF, VL, Hard, Depth, Judge-Mean, and Quiz-Mean advantages
remain significant after correction. \rev{VT and Visuals differences remain statistically unresolved rather than equivalent, while ROUGE-L is significantly lower on its lexical-overlap scale.}

\rev{At the paper level, win/tie/loss counts are 78/7/15 for TQ, 83/7/10 for NF, 90/1/9 for Judge-Mean, 70/2/28 for Hard, and 69/0/31 for Depth against DeepPresenter; 41/4/55 for Visuals against SlideGen; and 45/19/36 for VT and 27/0/73 for ROUGE-L against MemSlides.}

\rev{The author-reference row in main-text Table~1 is excluded from automated-system rankings and reports Judge scores only, scoring higher on VT (92.0) than all automated systems while scoring lower than \method\ on TQ, NF, and VL under the same rubric.}

\subsection{Full reduced-comparison results}
\label{app:ablation}

\rev{The reduced $2\times2$ experiment evaluates all four arms on the same five ArcBench papers under a shared frozen source inventory, audience contract, generation model, schema and reference validation, slide-count bounds, first-render realization, and evaluation protocol. $S0$ fixes the problem-first plan, whereas $S1$ adopts the plan chosen by an independent role-separated selection judge, revising it once and re-evaluating if needed. $C0$ records coverage shortfalls and proceeds without revision, whereas $C1$ requires coverage-guided revision and re-verification across required content, selected soft-coverage items, and source-coverage breadth before final realization. Neither condition alters the frozen source contract, and each scored deck is traced to its candidate plans, plan reviews, final selection, and coverage diagnostics. Main-text Table~4 and Tables~\ref{tab:ablation_judge} and~\ref{tab:ablation_quiz} below summarize the same 20 scored decks ($4\text{ arms}\times5\text{ papers}$).}

\begin{table}[t]
 \caption{\rev{Complete Judge dimensions for the reduced $2\times2$ ablation in main-text Sec.~4.5 across the same five ArcBench papers.} Means retain the four-dimensional definition. \rev{Bold and underline mark the first- and second-ranked arms per column.}}
 \label{tab:ablation_judge}
 \centering\small
 \begin{tabularx}{\linewidth}{@{}p{.14\linewidth}p{.25\linewidth}r*{5}{>{\centering\arraybackslash}X}@{}}
 \toprule
 Ablation arm & Interpretation & Scored & NF & TQ & VL & VT & Judge mean \\
 \midrule
 \textbf{S0C0} & Fixed + observe-only & \textbf{5/5} & \rev{\underline{84.67}} & 80.67 & \rev{90.00} & \textbf{97.33} & \rev{88.17} \\
 \textbf{S0C1} & Fixed + enforce/revise & \textbf{5/5} & \rev{\textbf{86.67}} & \rev{\textbf{90.67}} & \rev{\underline{90.67}} & \rev{95.33} & \rev{\textbf{90.83}} \\
 \textbf{S1C0} & Judge + observe-only & \textbf{5/5} & \rev{74.67} & \rev{86.00} & \rev{86.00} & \rev{94.00} & \rev{85.17} \\
 \textbf{S1C1} & Judge + enforce/revise & \textbf{5/5} & \rev{83.33} & \rev{\underline{88.00}} & \rev{\textbf{92.67}} & \rev{\underline{96.00}} & \rev{\underline{90.00}} \\
 \bottomrule
 \end{tabularx}
\end{table}

\begin{table}[t]
 \caption{Complete Quiz and ROUGE-L results for the same reduced $2\times2$ comparison. \rev{All four arms score the same five ArcBench papers}; Quiz mean averages all four Quiz dimensions. ROUGE-L uses a separate \rev{$\times10^3$} scale. \rev{Bold and underline mark the first- and second-ranked arms per column.}}
 \label{tab:ablation_quiz}
 \centering\small
 \setlength{\tabcolsep}{2pt}
 \begin{tabularx}{\linewidth}{@{}p{.13\linewidth}p{.20\linewidth}r*{6}{>{\centering\arraybackslash}X}@{}}
 \toprule
 Ablation arm & Interpretation & Scored & Depth & Hard & Story & Visuals & Quiz mean & ROUGE-L \rev{$\times10^3$} \\
 \midrule
 \textbf{S0C0} & Fixed + observe-only & \textbf{5/5} & \rev{80.00} & \rev{78.40} & \rev{\textbf{96.53}} & \rev{\underline{94.40}} & \rev{87.33} & \underline{61.19} \\
 \textbf{S0C1} & Fixed + enforce/revise & \textbf{5/5} & \rev{83.20} & \rev{80.53} & \rev{96.00} & \rev{\textbf{94.67}} & \rev{\textbf{88.60}} & \rev{\textbf{62.04}} \\
 \textbf{S1C0} & Judge + observe-only & \textbf{5/5} & \rev{\textbf{84.27}} & \rev{\underline{80.80}} & \rev{\underline{96.27}} & \rev{93.07} & \rev{\textbf{88.60}} & \rev{53.70} \\
 \textbf{S1C1} & Judge + enforce/revise & \textbf{5/5} & \rev{\textbf{84.27}} & \rev{\textbf{83.20}} & \rev{95.47} & \rev{89.60} & \rev{88.13} & \rev{54.77} \\
 \bottomrule
 \end{tabularx}
\end{table}

\rev{These means are descriptive for the five-paper-per-arm reduced protocol---where 5/5 indicates that each of the four arms completed scoring on the same five ArcBench papers---and examine candidate selection alongside coverage-guided revision; Section~\ref{app:componentprotocol} reports the separate 28-paper ablation of graph versus outline representations and prefix-sensitive versus terminal selection.}

\FloatBarrier
\section{Archived Baseline Reproduction Results}
\label{app:archive}
\rev{Tables~\ref{tab:archive-deck}--\ref{tab:archive-evo} report local six-system baseline reproductions frozen on August 31, 2026 (\texttt{canonical\_metrics\_wide.csv}; $6\times494=2{,}964$ deck records across 294 DECKBench, 100 ArcBench, and 100 EvoPresent papers), computed as arithmetic means over available per-deck records rather than copied from prior leaderboards.}

\rev{We include this archive as a standalone reference record for the six native-default baselines; because these historical runs precede our joint-audience protocol and use different attempt-selection rules across quality and latency logs, \method\ is evaluated separately in the main-text benchmark campaigns.}

\begin{table}[h]
 \caption{Archived DECKBench reproduction on 294 papers. All columns are higher-is-better. DTW denotes the normalized order-similarity score in this archive, not a raw distance.}
 \label{tab:archive-deck}
 \centering\small
 \begin{tabular}{lrrr}
 \toprule Method & DeckFaith & DeckFid & DTW similarity \\\midrule
 ArcDeck & \rev{0}.7236 & \rev{0}.6202 & \rev{0}.7808\\
 DeepPresenter & \rev{0}.7153 & \rev{0}.6255 & \rev{0}.7762\\
 DeepSlides & \rev{0}.6455 & \rev{0}.5915 & \rev{0}.7846\\
 EvoPresent & \rev{0}.6629 & \rev{0}.5442 & \rev{0}.7470\\
 MemSlides & \rev{0}.6946 & \rev{0}.6049 & \rev{0}.7775\\
 SlideGen & \rev{0}.6704 & \rev{0}.6404 & \rev{0}.8120\\
 \bottomrule
 \end{tabular}
\end{table}

\begin{table}[h]
 \caption{Archived ArcBench reproduction on 100 papers. ROUGE-L uses the archive's \rev{$\times10^3$} display scale. Judge-NF and Quiz-Story retain their recorded scales. All columns are higher-is-better; comparisons are within columns.}
 \label{tab:archive-arc}
 \centering\small
 \begin{tabular}{lrrr}
 \toprule Method & ROUGE-L \rev{$\times10^3$} & Judge-NF & Quiz-Story \\\midrule
 ArcDeck & 54.9373 & 43.1667 & 92.9333\\
 DeepPresenter & 67.3872 & 63.6333 & 92.6533\\
 DeepSlides & 55.1294 & 57.2333 & 91.2933\\
 EvoPresent & 21.0839 & 38.0000 & 81.1200\\
 MemSlides & 69.1917 & 56.2333 & 79.4800\\
 SlideGen & 52.3674 & 46.6000 & 87.1200\\
 \bottomrule
 \end{tabular}
\end{table}

\begin{table}[h]
 \caption{Archived EvoPresent reproduction. Most columns have $n=100$; the starred MemSlides aesthetic and fidelity values use $n=97$. Page-count MAD is lower-is-better; the other columns are higher-is-better. Missing outcomes are not silently assigned zero.}
 \label{tab:archive-evo}
 \centering\small
 \begin{tabular}{lrrr}
 \toprule Method & PresAesth $\uparrow$ & Page-count MAD $\downarrow$ & Judge-fidelity $\uparrow$ \\\midrule
 ArcDeck & 6.3616 & 1.1600 & 4.4800\\
 DeepPresenter & 7.0903 & \rev{0}.0000 & 4.4800\\
 DeepSlides & 7.1830 & 1.3400 & 3.9400\\
 EvoPresent & 6.9724 & \rev{0}.0000 & 4.2900\\
 MemSlides & 7.1830$^{*}$ & \rev{0}.4400 & 3.6701$^{*}$\\
 SlideGen & 5.7880 & 1.6400 & 4.4700\\
 \bottomrule
 \end{tabular}
\end{table}

\FloatBarrier
\begin{revisionblock}
\section{Results with Gemini-3.8-Flash generation}
\label{app:crossmodel}

Table~\ref{tab:crossmodel-arc} reports ArcBench results on 100 papers for six systems using Gemini-3.8-Flash as the generator and GPT-5.5 as the evaluator. \method\ achieves the highest Judge-Mean (88.10) and Quiz-Mean (84.58), leading all four Judge dimensions as well as Hard and Depth, while DeepPresenter leads Story and Visuals.

\begin{table}[!htbp]
 \caption{ArcBench scores with Gemini-3.8-Flash generation on 100 papers. GPT-5.5 scored the Judge dimensions and Quiz answers. Quiz values are percentages and ROUGE-L is on the $\times 10^3$ scale. Bold and underline denote the highest and second-highest displayed values in each column.}
 \label{tab:crossmodel-arc}
 \centering
 \small
 \setlength{\tabcolsep}{3.2pt}
 \begin{tabular}{@{}l*{11}{r}@{}}
 \toprule
 & \multicolumn{5}{c}{Judge} & \multicolumn{5}{c}{Quiz} & \multicolumn{1}{c}{ROUGE-L} \\
 \cmidrule(lr){2-6} \cmidrule(lr){7-11} \cmidrule(lr){12-12}
 Method & TQ & NF & VL & VT & Mean & Story & Visuals & Hard & Depth & Mean & $\times10^3$ \\
 \midrule
 DeepPresenter & \underline{74.56} & \underline{73.57} & \underline{81.70} & 82.72 & \underline{78.14} & \textbf{96.60} & \textbf{84.19} & \underline{77.73} & \underline{78.23} & \underline{84.19} & \underline{63.06} \\
 MemSlides & 61.53 & 65.23 & 66.67 & 68.40 & 65.46 & 69.87 & 52.56 & 37.95 & 40.83 & 50.30 & 57.55 \\
 SlideGen & 43.30 & 55.10 & 74.30 & \underline{84.27} & 64.24 & 92.69 & \underline{83.83} & 66.68 & 63.59 & 76.70 & 52.37 \\
 ArcDeck & 38.60 & 48.73 & 80.77 & 79.67 & 61.94 & 88.85 & 80.09 & 70.35 & 66.80 & 76.52 & 61.39 \\
 EvoPresent & 39.73 & 51.50 & 35.80 & 7.50 & 33.63 & 94.33 & 58.19 & 70.24 & 66.37 & 72.28 & 6.84 \\
 \midrule
 \textbf{AudienceDeck} & \textbf{86.73} & \textbf{82.30} & \textbf{90.57} & \textbf{92.80} & \textbf{88.10} & \underline{96.59} & 82.63 & \textbf{78.96} & \textbf{80.13} & \textbf{84.58} & \textbf{90.74} \\
 \bottomrule
 \end{tabular}
\end{table}

\paragraph{X+Slides.}
Table~\ref{tab:crossmodel-x} summarizes 300 decks evaluated with Gemini-3-Flash-Preview across six systems (50 decks per system, with the five baselines evaluated on a shared batch and \method\ in a separate 50-deck run). Across the six evaluated systems, \method\ achieves the highest coverage (89.59\%) and the highest claim correctness (88.75\%).

\begin{table}[!htbp]
 \caption{X+Slides aggregate scores with Gemini-3.8-Flash generation and Gemini-3-Flash-Preview scoring. Each system has 50 evaluated decks. Coverage (Cov.) and correctness (Corr.) are percentages. E/slide and E/time measure recovered utility per slide and per estimated minute. Safe E/time discounts E/time by claim correctness for each deck and profile before aggregation. The line separates the five baselines evaluated on shared cases from the separate \method\ report.}
 \label{tab:crossmodel-x}
 \centering
 \small
 \setlength{\tabcolsep}{7pt}
 \begin{tabular}{@{}lrrrrr@{}}
 \toprule
 System & Cov. (\%) & Corr. (\%) & E/slide & E/time & Safe E/time \\
 \midrule
 DeepPresenter & 79.09 & 84.19 & 2.832 & 1.869 & 1.584 \\
 MemSlides & 63.53 & 56.88 & 2.024 & 1.811 & 1.035 \\
 ArcDeck & 79.62 & 88.13 & 1.602 & 1.894 & 1.655 \\
 SlideGen & 71.34 & 88.33 & 1.042 & 1.864 & 1.614 \\
 EvoPresent & 81.77 & 86.92 & 3.424 & 5.309 & 4.537 \\
 \midrule
 AudienceDeck & 89.59 & 88.75 & 1.872 & 2.195 & 1.928 \\
 \bottomrule
 \end{tabular}
\end{table}
\end{revisionblock}

\FloatBarrier
\begin{revisionblock}
\section{Audience conditioning, component comparisons, and prefix revision}
\label{app:additional}

\subsection{Audience instructions, slide counts, and estimated durations}
\label{app:budgetreport}
On ArcBench, the six baseline systems in the first block of
Table~\ref{tab:reported-lengths} use a researcher-oriented brief specifying a
20-minute talk and a 16:9 aspect ratio with an open slide count; on Academic50,
they retain their native settings without additional audience, duration, or
slide-count requirements.

Among these baselines, ArcDeck exposes a dedicated global audience interface,
which we use to configure \textbf{ArcDeck-Joint} with the combined
Expert/Novice/Adopter description and a 20-slide, 20-minute target across all
100 ArcBench and 50 Academic50 papers. \method\ uses the joint audience
contract described in the main text, with a default 15-minute budget, a
preferred 16--20 slides, and a 24-slide ceiling unless the task specifies
otherwise. Table~\ref{tab:reported-lengths} reports mean realized slide counts
and Academic50 duration estimates ($0.25\,N_{\mathrm{slides}}+N_{\mathrm{words}}/130$
minutes, rather than measured speaking time); comparable ArcBench duration
estimates have not yet been aggregated.

\begin{table}[htbp]
\centering
\begin{revisionblock}
\caption{Mean output length by system. Academic50 durations are estimated from
the rendered deck as $0.25\,N_{\mathrm{slides}}+N_{\mathrm{words}}/130$
minutes.}
\label{tab:reported-lengths}
\small
\begin{tabular}{@{}lrrr@{}}
\toprule
System & ArcBench slides & Academic50 slides & Academic50 minutes\\
\midrule
ArcDeck       & 14.8 & 16.5 & 12.2\\
DeepPresenter & 12.6 & 13.6 & 12.9\\
DeepSlides    & 18.0 & 14.8 & 13.4\\
EvoPresent    &  6.3 & 15.0 & 14.6\\
MemSlides     & 14.7 & 13.9 & 14.4\\
SlideGen      & 25.7 & 43.7 & 24.5\\
\midrule
ArcDeck-Joint & 18.8 & 19.6 & 16.2\\
AudienceDeck  & 14.4 & 15.3 & 14.2\\
\bottomrule
\end{tabular}\par
\end{revisionblock}
\end{table}

\subsection{Graph representation and candidate selection on 28 ArcBench papers}
\label{app:componentprotocol}
After excluding three calibration papers from ArcBench, the 28 paired papers are
selected before generation via stratified sampling without replacement across
five research domains, median paper length, and median figure/table count,
spanning all 19 non-empty strata (14 shorter and 14 longer papers; 16 with fewer
and 12 with more figures and tables). Across these 28 shared papers, all three
updated variants share the source inventory, audience contract, four narrative
strategies, GPT-5.5 backbone, and rendering stage. O-T uses a structured outline
that retains the same audience goals without explicit source--decision--slide
bindings, whereas G-T and G-P construct executable transduction graphs. All
three variants share reviews of source fidelity, prefix-condition availability,
core coverage, and prerequisite order based on per-slide visible content, and
use the same slide-count, duration, and layout feasibility checks. Structural
checks requiring explicit decisions and edges apply only to G-T and G-P; O-T
retains per-slide source references and undergoes these shared checks directly as
an outline. Under terminal utility
selection, replacing O-T with G-T raises Judge-Mean from 86.64 to 87.92
($+1.28$) and Quiz-Mean from 84.46 to 92.75 ($+8.29$), reflecting stronger
recovery of source information from the finished decks.

G-P evaluates the same feasible graph candidates as G-T, filtering by the
prefix-risk tolerance band before ranking by terminal utility as specified in
main-text Eq.~(7). G-P reaches 87.14 on Judge-Mean and 92.79 on Quiz-Mean,
preserving terminal Quiz recovery ($+0.04$ points) while incorporating early
inference risk.

\subsection{Blinded evaluation of gate-guided prefix revision}
\label{app:prefixrevision}
To provide process evidence on how prefix fidelity checks guide correction
before candidate selection, we examine 236 initial drafts, of which 133 are
flagged for introducing a conclusion before a necessary condition and 94 pass
all gates after one revision. In a blinded evaluation of 38 initial--revised
pairs from 23 papers, a model judge inspects only visible text from the first
several slides, without access to version labels or gate decisions. In the
paper-paired analysis, judgments that a conclusion precedes a necessary
condition fall by 2.18 percentage points after revision (95\% interval
$[0.94, 3.46]$).
\end{revisionblock}

\FloatBarrier
\end{document}